%% file: main.tex
\documentclass[11pt]{article}
\usepackage[preprint]{acl}
\usepackage{times,latexsym}
\usepackage[T1]{fontenc}
\usepackage[utf8]{inputenc}
\usepackage{microtype,graphicx,booktabs,colortbl,amsmath,amsfonts,pifont}
\input{table_style}

\title{SciDet-Bench: Benchmarking AI-Generated Text Detection\\in Academic Writing}
\author{%
  Zhixin Cai$^{1,2}$ \quad Zhangchi Feng$^{1,2}$ \quad Yangyifei Luo$^{2}$ \quad Yaowei Zheng$^{1,3}$ \\[2pt]
  \textbf{Shiqi Gao}$^{1}$ \quad \textbf{Wenge Rong}$^{1}$ \quad \textbf{Jianxin Li}$^{1}$ \quad \textbf{Richong Zhang}$^{1}$\thanks{Corresponding author.} \\[5pt]
  \normalsize $^{1}$School of Computer Science and Engineering, Beihang University \\
  \normalsize $^{2}$SpeedAI \qquad $^{3}$LlamaFactory \\[4pt]
  \normalsize \textbf{Project Page:} \url{https://speedai.com/research/scidet-bench}}
\makeatletter
\ifacl@anonymize\else
\hypersetup{
  pdftitle={SciDet-Bench: Benchmarking AI-Generated Text Detection in Academic Writing},
  pdfauthor={Zhixin Cai, Zhangchi Feng, Yangyifei Luo, Yaowei Zheng, Shiqi Gao, Wenge Rong, Jianxin Li, Richong Zhang}
}
\fi
\makeatother
\begin{document}
\raggedbottom
\maketitle
\input{sections/00_abstract}

\input{sections/01_introduction}
\input{sections/02_related_work}
\input{sections/03_scidet_bench}
\input{sections/04_experiments}%
\input{sections/05_diagnostic_analysis}
\input{sections/06_conclusion}
\input{sections/07_limitations}
\input{sections/08_ethical_considerations}\bibliography{references}
\appendix
\input{sections/09_appendix_a_construction}
\input{sections/10_appendix_b_experimental_details}
\input{sections/11_appendix_c_detection_results}
\input{sections/12_appendix_d_writing_tasks}
\input{sections/13_appendix_e_humanization}
\input{sections/14_appendix_f_calibration}
\input{sections/15_appendix_g_linguistic_analysis}\end{document}

%% file: table_style.tex
\usepackage{xcolor,array,multirow,fix-cm}
\definecolor{TableGroup}{HTML}{EEF2F5}
\definecolor{TableMuted}{HTML}{5B6874}
\definecolor{TableTrained}{HTML}{315E83}
\definecolor{TableFree}{HTML}{94633E}
\newcolumntype{C}[1]{>{\centering\arraybackslash}m{#1}}

\newcommand{\detectorref}[2]{\mbox{#1\,{\fontsize{6.9}{8}\selectfont\citep{#2}}}}

%% file: sections/00_abstract.tex
\begin{abstract}
In academic writing, researchers use large language models to draft new passages and revise existing prose.
These diverse uses blur the boundary between human and AI writing, complicating the detection of AI-generated academic text.
Despite extensive research on AI-generated text detection, existing evaluations offer limited insight into how different writing practices and subsequent revisions affect detectability.
To address this gap, we introduce \textbf{SciDet-Bench}, a benchmark in which eight generators perform four academic writing tasks on the same 1,000 human-written paragraphs, and six humanizers independently rewrite the resulting AI-generated passages.
Our evaluation reveals that only 3 of 27 detectors achieve an overall recall above 50\% at a 5\% false-positive rate.
A closer look at recall across writing tasks shows that detection is particularly challenging when LLMs revise existing prose or expand technical notes.
This disparity extends beyond lexical overlap to differences in syntactic and discourse structure.
Moreover, different humanizers exhibit complementary evasion patterns, making performance against individual attacks an unreliable indicator of overall robustness.
These findings provide practical guidance for developing more robust AI-generated text detectors and designing more reliable evaluation protocols for academic writing across the publication process.
\end{abstract}

%% file: sections/01_introduction.tex
\section{Introduction}
Large language models (LLMs) have become widely used for generating and editing text across diverse domains, including journalism, education, and scientific communication \citep{raid,beemo}. At the same time, their ability to produce fluent, human-like text has raised growing concerns about content authenticity, plagiarism, and misinformation \citep{detectrl,detectrlx}. In response to these concerns, substantial research has focused on detecting AI-generated text and benchmarking detectors across domains, languages, and generators \citep{mage,raid,detectrl}.

Among these domains, academic writing warrants particular attention. Researchers increasingly rely on LLMs throughout manuscript preparation, from developing initial ideas into prose to refining and polishing existing text \citep{gpabench,mgtacademic,codarbio}. As a result, these diverse uses blur the boundary between human and AI writing, making reliable detection particularly challenging in academic settings.

Existing benchmarks have evaluated AI-generated text detection across diverse domains and generators \citep{mage,raid,detectrl}, with growing attention to academic writing \citep{gpabench,mgtacademic} and robustness against text editing and adversarial attacks \citep{beemo,detectrlx,thbench}. However, comparisons across writing tasks often involve different source materials, making it difficult to separate task differences from variation in topic. Moreover, recall for individual humanizers tells us little about whether they evade detection on the same passages. A systematic evaluation of academic AI-text detection therefore requires controlled comparisons across both writing and rewriting processes.

\begin{figure*}[!t]
\centering\includegraphics[width=0.98\textwidth]{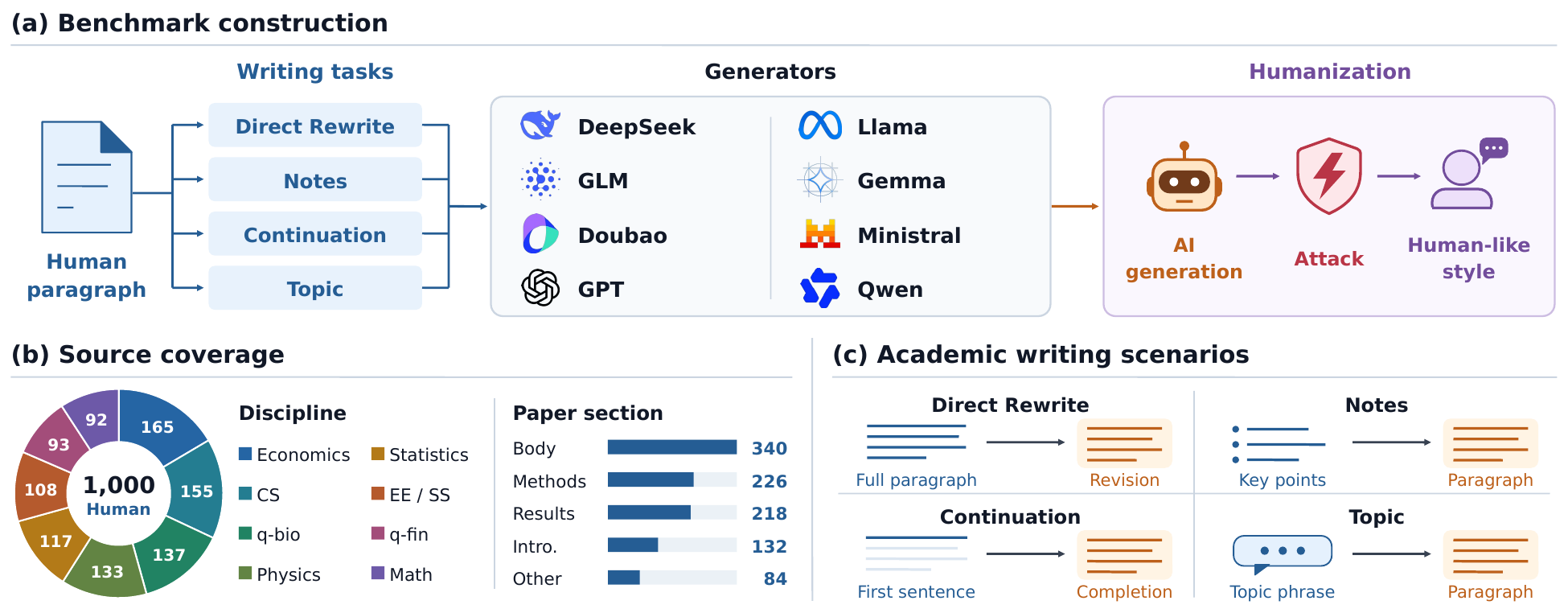}
\caption{SciDet-Bench. (a) Eight generators perform four writing tasks on the same human paragraph. Six humanizers independently rewrite each AI generation to mimic human writing and evade detection. (b) Human paragraph counts by discipline and section. (c) The four academic writing tasks differ in the input provided to the generator (blue) and the text it produces (orange).}\label{fig:design}
\end{figure*}

To this end, we introduce \textbf{SciDet-Bench}, a large-scale benchmark for evaluating AI-generated text detection in academic writing (Figure~\ref{fig:design}). Starting from 1,000 human-written paragraphs spanning 8 academic disciplines, we employ 8 LLMs to generate academic passages under 4 representative writing tasks. Six humanizers then independently rewrite each AI generation. By tracing these generations and their rewrites back to shared human sources, SciDet-Bench enables controlled comparisons of detectability across writing practices and humanization attacks. In total, SciDet-Bench comprises 31,997 AI generations and 189,428 humanized texts.

We evaluate 27 detectors on SciDet-Bench and find that most struggle to identify AI-generated academic text and exhibit limited robustness against humanization attacks. At a 5\% false-positive rate, only 3 detectors achieve overall recall above 50\%, and the highest joint recall across all six humanizers is 22.1\%. Further analysis reveals substantial variation in detectability across academic writing tasks. Revisions of human prose and expansions of technical notes are generally harder to detect than continuations and topic-based generations. Beyond lexical overlap, syntactic and discourse features help predict which passages detectors miss. 
We also find that different humanizers evade detection on partly distinct sets of passages, even among rewrites with high semantic fidelity. Finally, we show that the choice of human references and calibration data can substantially affect measured detector performance.

In summary, SciDet-Bench enables a systematic evaluation of AI-generated text detection across diverse academic writing practices and humanization attacks. By revealing how writing and rewriting processes shape detectability, our benchmark offers guidance for developing detectors that generalize across writing practices and remain robust to humanization attacks, while informing the design of more reliable evaluation protocols.

%% file: sections/02_related_work.tex
\section{Related Work}

\subsection{AI Text Detection Methods}
Training-based detectors learn to distinguish human and AI writing from labeled examples \citep{mage}. To improve robustness to paraphrasing, adversarial training exposes classifiers to rewrites designed to evade detection \citep{radar,conpara}. Training-free methods can score a passage directly from language model predictions. Some use token ranks or probability curvature \citep{gltr,lrr,fast}, while others compare the predictions of two models \citep{binoculars}. Revision-based methods instead measure how much a passage changes when a model edits it for clarity or grammatical correctness \citep{revisedetect,gec}.

\subsection{Academic AI Text Detection}
Academic benchmarks distinguish composing, completing, and polishing scientific abstracts \citep{gpabench}. The model may receive only a title, the opening sentences, or the full abstract, respectively. Beyond the writing task, linguistic studies examine how human and AI writing differ in vocabulary and syntax \citep{linguisticprofiling}. At the discipline level, researchers study how well detectors transfer across STEM, the social sciences, and the humanities \citep{mgtacademic}.

\subsection{Humanization Attacks}
Editing can affect detectability even when the editor's goal is to improve the text \citep{beemo}. Humanization attacks deliberately exploit this sensitivity by paraphrasing AI-generated passages to evade detection \citep{detectrl,detectrlx}. Some approaches use detector feedback to train paraphrasing models, and the resulting attacks can transfer to detectors unseen during training \citep{stealth}. Evaluations weigh evasion rates against semantic fidelity, fluency, and computational cost \citep{thbench}.

%% file: sections/03_scidet_bench.tex
\section{SciDet-Bench}\label{sec:benchmark}

\subsection{Benchmark Construction}\label{sec:construction}
\paragraph{Problem formulation.}
Given a passage $x\in\mathcal{X}$, a detector predicts whether a human ($y=0$) or an AI system ($y=1$) produced the text. SciDet-Bench links each human paragraph $x^{\mathrm{H}}$ to an AI generation $x^{\mathrm{A}}$ and each generation to its humanized versions $x^{\mathrm{R}}$ (Figure~\ref{fig:design}). For writing task $\tau$, we construct a prompt $c_\tau(x^{\mathrm{H}})$ from the paragraph. We sample from generator $g$ and humanizer $e$ in sequence.
\begin{equation}\label{eq:generation}
x^{\mathrm{A}}\sim p_g(\,\cdot\mid c_\tau(x^{\mathrm{H}})),\quad
x^{\mathrm{R}}\sim p_e(\,\cdot\mid x^{\mathrm{A}}).
\end{equation}
The retained human paragraphs ($\mathcal{D}_{\mathrm{H}}$), AI generations ($\mathcal{D}_{\mathrm{A}}$), and humanized texts ($\mathcal{D}_{\mathrm{R}}$) form the labeled benchmark $\mathcal{D}\subseteq\mathcal{X}\times\{0,1\}$.
\begin{equation}\label{eq:labelled-data}
\mathcal{D}=(\mathcal{D}_{\mathrm{H}}\times\{0\})\cup\bigl((\mathcal{D}_{\mathrm{A}}\cup\mathcal{D}_{\mathrm{R}})\times\{1\}\bigr).
\end{equation}
Both direct rewrites of human paragraphs and subsequent humanizations carry the AI label. Detector $d$ sees only $x$ and returns a score $s_d(x)\in\mathbb{R}$. At threshold $t$, its decision is $f_d(x;t)=\mathbf{1}\{s_d(x)\geq t\}$, where $1$ denotes an AI prediction.

\paragraph{Human sources.}
To sample writing that predates widespread LLM use, we select 1,000 English paragraphs from 292 arXiv papers posted before 2021. The sample spans introductions, methods, results, and other sections across eight disciplines. We require at least 100 words for sufficient context and cap each paper's contribution at eight paragraphs to limit its influence.

\paragraph{Academic writing tasks.}
We design four tasks to reflect how researchers use LLMs at different stages of manuscript preparation \citep{gpabench,mgtacademic}. We derive all four inputs from the same human paragraph so that the topic stays comparable across tasks.
\begin{itemize}\setlength{\itemsep}{1pt}\setlength{\parskip}{0pt}\setlength{\parsep}{0pt}
\item \textbf{Direct Rewrite.} We ask the model to improve the paragraph's clarity and fluency while preserving its meaning.
\item \textbf{Notes.} We extract technical notes from the paragraph and ask the model to turn them into prose.
\item \textbf{Continuation.} The model continues the paragraph from its opening sentence. We retain only the continuation.
\item \textbf{Topic.} The model writes from a short topic phrase and a paragraph role extracted from the source.
\end{itemize}

\paragraph{Generator models.}
We apply every task to every source with eight generators. We use four frontier-scale models accessed via APIs (DeepSeek-V4.1-Flash \citep{deepseekv41flash}, GLM-5.3-Flash \citep{glm53flash}, Doubao-Seed-2.1-Turbo \citep{doubaoseed21}, and GPT-6 Luna \citep{gpt6luna}) and four compact open-weight models (Llama-3.1-8B-Instruct \citep{llama3}, Gemma-4-12B-it \citep{gemma4}, Ministral-3-14B-Instruct \citep{ministral3}, and Qwen3.5-9B \citep{qwen35}). We retain 31,997 AI generations (Appendix~\ref{app:config}).

\paragraph{Humanization attacks.}
Academic editing typically involves revising prose. We therefore focus on \emph{humanization attacks}, in which a model rewrites an AI generation to evade detection \citep{thbench}. This setting complements character-level attacks such as typos and homoglyph substitutions \citep{raid,detectrlx}. We use six humanizers, each with its own fixed prompt. Jialin \citep{jialinhumanizer}, StealthRL \citep{stealth}, DetectRL-X \citep{detectrlx}, AuthorMist \citep{authormist}, Smaug \citep{smaughumanizer}, and GoHumanize \citep{gohumanize} independently rewrite each AI generation. After filtering out incorrectly formatted outputs and verbatim copies, we retain 189,428 humanized texts.

\input{tables/draft_results}

\subsection{Evaluation Protocol}\label{sec:evaluation}
\paragraph{Detection at a fixed false-positive rate.}
For threshold $t$ and a set of AI texts $S\subseteq\mathcal{D}_{\mathrm{A}}\cup\mathcal{D}_{\mathrm{R}}$, we compute the empirical false-positive rate (FPR) and recall (TPR) as follows.
\begin{equation}\label{eq:rates}
\begin{aligned}
\widehat{\mathrm{FPR}}_d(t)&=\frac{1}{|\mathcal{D}_{\mathrm{H}}|}\sum_{x\in\mathcal{D}_{\mathrm{H}}} f_d(x;t),\\
\widehat{\mathrm{TPR}}_d(S;t)&=\frac{1}{|S|}\sum_{x\in S} f_d(x;t).
\end{aligned}
\end{equation}
For each detector $d$, we select the most permissive threshold $t_d$ that keeps the empirical FPR at or below 5\% on $\mathcal{D}_{\mathrm{H}}$. We hold this threshold fixed across writing tasks, generators, and humanizers.

\paragraph{Paired comparisons.}
For paired comparisons, we hold the human source and generator fixed. We use the 7,997 source--generator pairs with valid outputs for all four tasks.

\paragraph{Robustness to humanization.}
To compare humanizers on the same inputs, we use the set $\mathcal{P}$ of 29,651 AI generations with valid rewrites from all six humanizers. Let $\mathcal{P}_e$ denote the corresponding rewrites by humanizer $e$. At the same threshold $t_d$, we measure the change in recall as
\begin{equation}
\Delta_{d,e} = R_d(\mathcal{P}_e) - R_d(\mathcal{P}),
\end{equation}
where $R_d(S)=\widehat{\mathrm{TPR}}_d(S;t_d)$. We express this difference in percentage points (pp). To measure robustness across tools, we report \emph{joint recall}, the proportion of AI generations in $\mathcal{P}$ for which detector $d$ flags all six rewrites.

%% file: tables/draft_results.tex
\begin{table*}[t]
\input{tables/draft_table_body}
\caption{Recall (\%) on AI generations by generator and writing task at 5\% human FPR.}\label{tab:drafts}
\end{table*}

%% file: tables/draft_table_body.tex
\centering
\fontsize{7.5}{9.3}\selectfont
\setlength{\tabcolsep}{0pt}\renewcommand{\arraystretch}{1.07}
\begin{tabular}{@{}C{123pt}@{\hspace{3pt}}C{32pt}C{19pt}C{26pt}C{19pt}@{\hspace{3pt}}C{23pt}C{25pt}C{29pt}C{22pt}@{\hspace{3pt}}C{23pt}C{23pt}C{31pt}C{22pt}@{\hspace{3pt}}C{26pt}@{}}\toprule
\multirow{2}{*}{\textbf{Detector}} & \multicolumn{4}{c}{\textbf{Frontier-scale models}} & \multicolumn{4}{c}{\textbf{Compact models (8B--14B)}} & \multicolumn{4}{c}{\textbf{Writing task}} & \textbf{All}\\
\cmidrule(lr){2-5}\cmidrule(lr){6-9}\cmidrule(lr){10-13}\cmidrule(l){14-14}
 & DeepSeek & GLM & Doubao & GPT & Llama & Gemma & Ministral & Qwen & Notes & Direct & Continue & Topic & AI Gen.\\
\midrule
\addlinespace[3pt]\rowcolor{TableGroup}\multicolumn{14}{c}{\strut\color{TableTrained}\bfseries\scshape Training-based (15)}\\\addlinespace[2pt]
\detectorref{Desklib Academic}{desklib_academic} & \cellcolor[HTML]{BFBFBF}47.0 & \cellcolor[HTML]{7DA7C6}52.4 & \cellcolor[HTML]{79A4C4}59.5 & \cellcolor[HTML]{7FA9C7}48.6 & \cellcolor[HTML]{709EC0}78.5 & \cellcolor[HTML]{72A0C1}73.1 & \cellcolor[HTML]{73A1C2}70.6 & \cellcolor[HTML]{6E9DC0}82.2 & \cellcolor[HTML]{89B0CC}35.3 & \cellcolor[HTML]{88AFCB}36.7 & \cellcolor[HTML]{BFBFBF}93.9 & \cellcolor[HTML]{BFBFBF}90.0 & \cellcolor[HTML]{76A3C3}64.0\\
\detectorref{Desklib General}{desklib} & \cellcolor[HTML]{91B5CF}27.9 & \cellcolor[HTML]{8CB2CD}32.3 & \cellcolor[HTML]{86ADCA}39.4 & \cellcolor[HTML]{8DB2CD}31.1 & \cellcolor[HTML]{75A2C3}67.5 & \cellcolor[HTML]{74A1C2}68.3 & \cellcolor[HTML]{7CA6C6}54.5 & \cellcolor[HTML]{6F9EC0}80.0 & \cellcolor[HTML]{94B7D0}25.4 & \cellcolor[HTML]{8CB1CD}32.5 & \cellcolor[HTML]{709EC0}78.1 & \cellcolor[HTML]{76A3C3}64.5 & \cellcolor[HTML]{7EA8C7}50.1\\
\detectorref{DeBERTa-ConPara}{conpara} & \cellcolor[HTML]{A2C0D6}16.2 & \cellcolor[HTML]{9DBDD4}19.0 & \cellcolor[HTML]{A0BFD5}17.4 & \cellcolor[HTML]{9DBDD4}18.8 & \cellcolor[HTML]{BFBFBF}86.8 & \cellcolor[HTML]{719FC1}75.0 & \cellcolor[HTML]{7DA7C6}51.8 & \cellcolor[HTML]{6F9EC0}79.9 & \cellcolor[HTML]{87AECB}37.6 & \cellcolor[HTML]{8CB1CD}32.3 & \cellcolor[HTML]{78A4C4}60.1 & \cellcolor[HTML]{7DA7C6}52.4 & \cellcolor[HTML]{81AAC8}45.6\\
\detectorref{MAGE Longformer}{mage} & \cellcolor[HTML]{BED3E2}6.4 & \cellcolor[HTML]{B8CFE0}7.7 & \cellcolor[HTML]{AAC5DA}12.6 & \cellcolor[HTML]{A6C3D8}14.3 & \cellcolor[HTML]{8DB2CD}31.6 & \cellcolor[HTML]{8BB0CC}33.9 & \cellcolor[HTML]{94B7D0}25.3 & \cellcolor[HTML]{7EA8C7}49.8 & \cellcolor[HTML]{ACC7DB}11.5 & \cellcolor[HTML]{A3C1D7}15.8 & \cellcolor[HTML]{89AFCB}36.0 & \cellcolor[HTML]{91B5CF}27.6 & \cellcolor[HTML]{97B9D2}22.7\\
\detectorref{RADAR}{radar} & \cellcolor[HTML]{C0D4E3}5.9 & \cellcolor[HTML]{D7E4EE}2.4 & \cellcolor[HTML]{DAE6EF}2.1 & \cellcolor[HTML]{C3D6E5}5.4 & \cellcolor[HTML]{7EA8C7}50.3 & \cellcolor[HTML]{8CB1CD}32.6 & \cellcolor[HTML]{DDE8F0}1.9 & \cellcolor[HTML]{ACC7DB}11.7 & \cellcolor[HTML]{CBDCE8}4.0 & \cellcolor[HTML]{C7D9E6}4.6 & \cellcolor[HTML]{8FB4CE}29.2 & \cellcolor[HTML]{9EBDD5}18.4 & \cellcolor[HTML]{A6C3D8}14.0\\
\detectorref{HC3 RoBERTa}{hc3} & \cellcolor[HTML]{DEE8F0}1.8 & \cellcolor[HTML]{EEF3F7}0.7 & \cellcolor[HTML]{F0F5F8}0.6 & \cellcolor[HTML]{D9E5EE}2.2 & \cellcolor[HTML]{9EBDD5}18.5 & \cellcolor[HTML]{BFD4E3}6.2 & \cellcolor[HTML]{FFFFFF}0.0 & \cellcolor[HTML]{F5F8FA}0.4 & \cellcolor[HTML]{E3ECF3}1.4 & \cellcolor[HTML]{D7E4EE}2.4 & \cellcolor[HTML]{BBD1E1}7.0 & \cellcolor[HTML]{C8DAE7}4.4 & \cellcolor[HTML]{CCDCE9}3.8\\
\detectorref{OpenAI RoBERTa}{solaiman2019} & \cellcolor[HTML]{E4EDF3}1.3 & \cellcolor[HTML]{EFF4F8}0.7 & \cellcolor[HTML]{F5F8FB}0.4 & \cellcolor[HTML]{EAF1F6}0.9 & \cellcolor[HTML]{ABC6DA}12.2 & \cellcolor[HTML]{DBE7EF}2.0 & \cellcolor[HTML]{DAE6EF}2.1 & \cellcolor[HTML]{F0F5F9}0.6 & \cellcolor[HTML]{E6EEF4}1.2 & \cellcolor[HTML]{E1EBF2}1.5 & \cellcolor[HTML]{C4D7E5}5.0 & \cellcolor[HTML]{D8E4EE}2.3 & \cellcolor[HTML]{D6E3ED}2.5\\
\detectorref{PAWN++}{wattle} & \cellcolor[HTML]{DAE6EF}2.1 & \cellcolor[HTML]{E3ECF3}1.4 & \cellcolor[HTML]{EBF2F6}0.8 & \cellcolor[HTML]{E1EBF2}1.5 & \cellcolor[HTML]{87AECB}37.9 & \cellcolor[HTML]{94B7D0}25.0 & \cellcolor[HTML]{D9E6EF}2.2 & \cellcolor[HTML]{9ABBD3}20.7 & \cellcolor[HTML]{E0EAF1}1.6 & \cellcolor[HTML]{D1E0EB}3.1 & \cellcolor[HTML]{97B8D1}23.4 & \cellcolor[HTML]{9FBED5}17.7 & \cellcolor[HTML]{ADC7DB}11.4\\
\detectorref{BiScope}{biscope} & \cellcolor[HTML]{CADBE8}4.1 & \cellcolor[HTML]{CFDFEA}3.3 & \cellcolor[HTML]{CCDDE9}3.8 & \cellcolor[HTML]{D0DFEA}3.2 & \cellcolor[HTML]{8EB3CE}30.6 & \cellcolor[HTML]{C1D5E4}5.7 & \cellcolor[HTML]{F6F9FB}0.3 & \cellcolor[HTML]{D3E1EC}2.9 & \cellcolor[HTML]{D5E3ED}2.6 & \cellcolor[HTML]{C7D9E7}4.5 & \cellcolor[HTML]{B2CBDE}9.4 & \cellcolor[HTML]{AFC9DC}10.4 & \cellcolor[HTML]{BCD2E2}6.7\\
\detectorref{MPU}{mpu} & \cellcolor[HTML]{BFD4E3}6.1 & \cellcolor[HTML]{C9DAE7}4.2 & \cellcolor[HTML]{D7E4EE}2.4 & \cellcolor[HTML]{B2CBDE}9.4 & \cellcolor[HTML]{83ABC9}43.3 & \cellcolor[HTML]{9BBCD3}20.2 & \cellcolor[HTML]{FDFDFE}0.1 & \cellcolor[HTML]{D8E4EE}2.3 & \cellcolor[HTML]{C6D8E6}4.8 & \cellcolor[HTML]{BED3E3}6.2 & \cellcolor[HTML]{9DBDD4}18.8 & \cellcolor[HTML]{A6C3D8}14.1 & \cellcolor[HTML]{AEC8DB}11.0\\
\detectorref{T5Sentinel}{t5sentinel} & \cellcolor[HTML]{A8C5D9}13.1 & \cellcolor[HTML]{A5C2D7}14.9 & \cellcolor[HTML]{AEC9DC}10.7 & \cellcolor[HTML]{9EBED5}18.1 & \cellcolor[HTML]{73A0C2}72.0 & \cellcolor[HTML]{78A4C4}61.7 & \cellcolor[HTML]{B0CADD}10.2 & \cellcolor[HTML]{7EA8C7}50.6 & \cellcolor[HTML]{8FB4CE}29.4 & \cellcolor[HTML]{98B9D2}22.5 & \cellcolor[HTML]{8DB2CD}31.2 & \cellcolor[HTML]{84ACC9}42.5 & \cellcolor[HTML]{8DB2CD}31.4\\
\detectorref{LLM-DetectAIve}{detectaive} & \cellcolor[HTML]{8AB0CC}35.1 & \cellcolor[HTML]{BFBFBF}56.6 & \cellcolor[HTML]{BFBFBF}78.1 & \cellcolor[HTML]{BFBFBF}58.1 & \cellcolor[HTML]{6E9DC0}83.2 & \cellcolor[HTML]{BFBFBF}83.6 & \cellcolor[HTML]{BFBFBF}92.1 & \cellcolor[HTML]{BFBFBF}93.2 & \cellcolor[HTML]{BFBFBF}73.7 & \cellcolor[HTML]{BFBFBF}69.8 & \cellcolor[HTML]{75A2C3}65.9 & \cellcolor[HTML]{6F9EC0}80.6 & \cellcolor[HTML]{BFBFBF}72.5\\
\detectorref{LLMDet}{llmdet} & \cellcolor[HTML]{DDE8F0}1.8 & \cellcolor[HTML]{E0EAF2}1.6 & \cellcolor[HTML]{E7EFF5}1.1 & \cellcolor[HTML]{E1EBF2}1.5 & \cellcolor[HTML]{CEDEEA}3.5 & \cellcolor[HTML]{E2EBF2}1.5 & \cellcolor[HTML]{E1EBF2}1.5 & \cellcolor[HTML]{F0F5F9}0.6 & \cellcolor[HTML]{D6E3ED}2.6 & \cellcolor[HTML]{D4E2EC}2.8 & \cellcolor[HTML]{EFF4F8}0.6 & \cellcolor[HTML]{F2F6F9}0.5 & \cellcolor[HTML]{E0EAF1}1.6\\
\detectorref{RepreGuard}{repreguard} & \cellcolor[HTML]{9CBCD4}19.7 & \cellcolor[HTML]{9CBCD4}19.6 & \cellcolor[HTML]{8FB3CE}30.0 & \cellcolor[HTML]{95B7D1}24.7 & \cellcolor[HTML]{76A3C3}64.1 & \cellcolor[HTML]{7AA5C5}57.9 & \cellcolor[HTML]{7CA7C6}53.7 & \cellcolor[HTML]{77A3C4}62.9 & \cellcolor[HTML]{9BBCD3}20.2 & \cellcolor[HTML]{A0BFD5}17.4 & \cellcolor[HTML]{75A2C3}67.6 & \cellcolor[HTML]{78A4C4}61.1 & \cellcolor[HTML]{84ACC9}41.6\\
\detectorref{MoSEs (LR)}{moses} & \cellcolor[HTML]{D6E3ED}2.5 & \cellcolor[HTML]{E4EDF3}1.3 & \cellcolor[HTML]{F5F8FA}0.4 & \cellcolor[HTML]{E4EDF3}1.3 & \cellcolor[HTML]{96B8D1}23.7 & \cellcolor[HTML]{D0DFEA}3.3 & \cellcolor[HTML]{FCFDFE}0.1 & \cellcolor[HTML]{FDFEFE}0.1 & \cellcolor[HTML]{E0EAF2}1.6 & \cellcolor[HTML]{D7E4EE}2.4 & \cellcolor[HTML]{BFD4E3}6.1 & \cellcolor[HTML]{BED3E3}6.2 & \cellcolor[HTML]{CADBE8}4.1\\
\addlinespace[3pt]\rowcolor{TableGroup}\multicolumn{14}{c}{\strut\color{TableFree}\bfseries\scshape Training-free scores (12)}\\\addlinespace[2pt]
\detectorref{Fast-DetectGPT}{fast} & \cellcolor[HTML]{CFDFEA}3.3 & \cellcolor[HTML]{DAE6EF}2.1 & \cellcolor[HTML]{D5E3ED}2.6 & \cellcolor[HTML]{D8E5EE}2.3 & \cellcolor[HTML]{83ABC9}43.1 & \cellcolor[HTML]{92B6CF}26.8 & \cellcolor[HTML]{DEE9F1}1.7 & \cellcolor[HTML]{B6CEDF}8.2 & \cellcolor[HTML]{D7E4EE}2.4 & \cellcolor[HTML]{CCDDE9}3.8 & \cellcolor[HTML]{9ABAD3}21.2 & \cellcolor[HTML]{9FBED5}17.7 & \cellcolor[HTML]{ADC8DB}11.2\\
\detectorref{Binoculars}{binoculars} & \cellcolor[HTML]{CCDDE9}3.7 & \cellcolor[HTML]{D8E5EE}2.3 & \cellcolor[HTML]{DCE7F0}2.0 & \cellcolor[HTML]{D7E4EE}2.4 & \cellcolor[HTML]{82ABC8}44.6 & \cellcolor[HTML]{91B4CF}28.3 & \cellcolor[HTML]{EBF2F6}0.8 & \cellcolor[HTML]{BDD3E2}6.5 & \cellcolor[HTML]{D5E3ED}2.6 & \cellcolor[HTML]{C9DBE8}4.2 & \cellcolor[HTML]{9ABBD3}20.7 & \cellcolor[HTML]{9FBED5}17.8 & \cellcolor[HTML]{ADC8DB}11.3\\
\detectorref{Log-Likelihood}{solaiman2019} & \cellcolor[HTML]{D9E5EE}2.2 & \cellcolor[HTML]{DEE8F0}1.8 & \cellcolor[HTML]{DFE9F1}1.7 & \cellcolor[HTML]{DDE8F0}1.8 & \cellcolor[HTML]{E8EFF5}1.1 & \cellcolor[HTML]{DAE6EF}2.1 & \cellcolor[HTML]{F2F6F9}0.5 & \cellcolor[HTML]{F1F6F9}0.5 & \cellcolor[HTML]{DDE8F0}1.8 & \cellcolor[HTML]{CDDDE9}3.7 & \cellcolor[HTML]{F9FBFD}0.2 & \cellcolor[HTML]{FAFCFD}0.2 & \cellcolor[HTML]{E2EBF2}1.5\\
\detectorref{Log-Rank}{lrr} & \cellcolor[HTML]{DBE6EF}2.1 & \cellcolor[HTML]{DEE9F1}1.7 & \cellcolor[HTML]{E2ECF2}1.4 & \cellcolor[HTML]{DEE9F1}1.8 & \cellcolor[HTML]{E3ECF3}1.4 & \cellcolor[HTML]{DBE7EF}2.0 & \cellcolor[HTML]{F3F7FA}0.4 & \cellcolor[HTML]{F2F6F9}0.5 & \cellcolor[HTML]{DFE9F1}1.7 & \cellcolor[HTML]{CEDEEA}3.4 & \cellcolor[HTML]{F7F9FB}0.3 & \cellcolor[HTML]{F8FAFC}0.3 & \cellcolor[HTML]{E2ECF2}1.4\\
\detectorref{DetectLLM-LRR}{lrr} & \cellcolor[HTML]{D8E4EE}2.3 & \cellcolor[HTML]{DEE9F1}1.7 & \cellcolor[HTML]{E9F0F5}1.0 & \cellcolor[HTML]{DDE8F0}1.8 & \cellcolor[HTML]{D3E1EC}2.9 & \cellcolor[HTML]{E1EBF2}1.5 & \cellcolor[HTML]{F6F9FB}0.3 & \cellcolor[HTML]{F6F9FB}0.3 & \cellcolor[HTML]{E2EBF2}1.5 & \cellcolor[HTML]{D1E0EB}3.1 & \cellcolor[HTML]{EDF3F7}0.7 & \cellcolor[HTML]{EEF4F8}0.7 & \cellcolor[HTML]{E1EBF2}1.5\\
\detectorref{Entropy}{gltr} & \cellcolor[HTML]{9ABBD3}20.8 & \cellcolor[HTML]{A8C5D9}13.1 & \cellcolor[HTML]{A0BFD6}17.0 & \cellcolor[HTML]{98B9D2}22.5 & \cellcolor[HTML]{B6CEDF}8.3 & \cellcolor[HTML]{AAC6DA}12.4 & \cellcolor[HTML]{94B7D0}25.5 & \cellcolor[HTML]{9CBCD4}19.8 & \cellcolor[HTML]{B8CFE0}7.8 & \cellcolor[HTML]{C1D5E4}5.6 & \cellcolor[HTML]{8AB0CC}35.2 & \cellcolor[HTML]{9ABBD3}21.2 & \cellcolor[HTML]{A0BFD5}17.4\\
\detectorref{Rank}{gltr} & \cellcolor[HTML]{DAE6EF}2.1 & \cellcolor[HTML]{DDE8F0}1.8 & \cellcolor[HTML]{DFE9F1}1.7 & \cellcolor[HTML]{D9E5EE}2.2 & \cellcolor[HTML]{CEDEEA}3.5 & \cellcolor[HTML]{D3E1EC}2.9 & \cellcolor[HTML]{F0F5F8}0.6 & \cellcolor[HTML]{E6EEF4}1.2 & \cellcolor[HTML]{E0EAF2}1.6 & \cellcolor[HTML]{CDDDE9}3.6 & \cellcolor[HTML]{E2EBF2}1.5 & \cellcolor[HTML]{E3ECF3}1.4 & \cellcolor[HTML]{DBE7EF}2.0\\
\detectorref{Lastde++}{lastde} & \cellcolor[HTML]{C6D9E6}4.6 & \cellcolor[HTML]{CADBE8}4.0 & \cellcolor[HTML]{BBD1E1}7.0 & \cellcolor[HTML]{CCDDE9}3.8 & \cellcolor[HTML]{8EB3CE}30.6 & \cellcolor[HTML]{9DBDD4}18.8 & \cellcolor[HTML]{D4E2EC}2.7 & \cellcolor[HTML]{AFC9DC}10.6 & \cellcolor[HTML]{E4ECF3}1.3 & \cellcolor[HTML]{D4E2EC}2.7 & \cellcolor[HTML]{9ABBD3}20.6 & \cellcolor[HTML]{A2C0D6}16.4 & \cellcolor[HTML]{B0C9DC}10.3\\
\detectorref{GECScore}{gec} & \cellcolor[HTML]{88AECB}37.4 & \cellcolor[HTML]{85ADCA}40.3 & \cellcolor[HTML]{84ACC9}41.9 & \cellcolor[HTML]{8CB1CD}33.0 & \cellcolor[HTML]{82AAC8}44.9 & \cellcolor[HTML]{7FA8C7}49.7 & \cellcolor[HTML]{94B6D0}25.7 & \cellcolor[HTML]{7FA8C7}49.3 & \cellcolor[HTML]{9CBCD4}19.5 & \cellcolor[HTML]{9FBED5}17.6 & \cellcolor[HTML]{7AA5C5}57.6 & \cellcolor[HTML]{75A2C3}66.5 & \cellcolor[HTML]{85ADCA}40.3\\
\detectorref{Revise-Detect}{revisedetect} & \cellcolor[HTML]{99BAD3}21.5 & \cellcolor[HTML]{93B6D0}26.1 & \cellcolor[HTML]{8BB1CC}33.3 & \cellcolor[HTML]{90B4CF}28.4 & \cellcolor[HTML]{7DA7C6}52.1 & \cellcolor[HTML]{7BA6C5}56.3 & \cellcolor[HTML]{9ABBD3}20.7 & \cellcolor[HTML]{87AECA}38.8 & \cellcolor[HTML]{8EB3CE}30.6 & \cellcolor[HTML]{94B7D0}25.0 & \cellcolor[HTML]{8CB1CD}32.5 & \cellcolor[HTML]{7EA8C7}50.5 & \cellcolor[HTML]{8AB0CC}34.6\\
\detectorref{ZipPy}{zippy} & \cellcolor[HTML]{CFDFEA}3.3 & \cellcolor[HTML]{D2E0EB}3.0 & \cellcolor[HTML]{D4E2EC}2.8 & \cellcolor[HTML]{CBDCE8}3.9 & \cellcolor[HTML]{99BAD2}21.7 & \cellcolor[HTML]{D2E0EB}3.0 & \cellcolor[HTML]{F3F7FA}0.4 & \cellcolor[HTML]{D1E0EB}3.1 & \cellcolor[HTML]{D2E1EB}2.9 & \cellcolor[HTML]{D4E2EC}2.7 & \cellcolor[HTML]{BAD0E1}7.3 & \cellcolor[HTML]{B9CFE0}7.6 & \cellcolor[HTML]{C4D7E5}5.1\\
\detectorref{PHD}{phd} & \cellcolor[HTML]{D7E4EE}2.4 & \cellcolor[HTML]{E9F0F5}1.0 & \cellcolor[HTML]{EAF1F6}0.9 & \cellcolor[HTML]{DFE9F1}1.7 & \cellcolor[HTML]{F3F7FA}0.5 & \cellcolor[HTML]{E9F0F5}1.0 & \cellcolor[HTML]{FAFCFD}0.2 & \cellcolor[HTML]{F8FAFC}0.3 & \cellcolor[HTML]{DEE9F1}1.7 & \cellcolor[HTML]{DAE6EF}2.1 & \cellcolor[HTML]{FEFEFE}0.0 & \cellcolor[HTML]{FFFFFF}0.0 & \cellcolor[HTML]{E9F0F5}1.0\\
\bottomrule\end{tabular}
\par\smallskip
{\fontsize{7.2}{8.5}\selectfont\setlength{\fboxsep}{1.2pt}
Recall (\%)\enspace \colorbox[HTML]{FFFFFF}{\makebox[15pt][c]{\strut $0$}}
\colorbox[HTML]{E8F0F5}{\makebox[15pt][c]{\strut $1$}}
\colorbox[HTML]{C4D7E5}{\makebox[15pt][c]{\strut $5$}}
\colorbox[HTML]{B1CADD}{\makebox[15pt][c]{\strut $10$}}
\colorbox[HTML]{9BBCD3}{\makebox[15pt][c]{\strut $20$}}
\colorbox[HTML]{85ADCA}{\makebox[15pt][c]{\strut $40$}}
\colorbox[HTML]{74A1C2}{\makebox[15pt][c]{\strut $70$}}
\colorbox[HTML]{6899BD}{\makebox[15pt][c]{\strut $100$}}\quad\colorbox[HTML]{BFBFBF}{\strut Column best}
\par}

%% file: sections/04_experiments.tex
\section{Experiments and Main Results}\label{sec:experiments}
\subsection{Experimental Setup}
We evaluate 27 public detectors at a 5\% FPR budget. The 15 \textbf{training-based} methods use trained classifiers or labeled reference examples. The 12 \textbf{training-free} methods use token statistics, text revision, compression, or embedding geometry. Table~\ref{tab:drafts} reports detector recall by generator and writing task. Table~\ref{tab:leaderboard} compares recall before and after rewriting by each humanizer and reports joint recall across all six humanizers.

\input{tables/leaderboard}

\subsection{Detection Performance}
\paragraph{Three detectors have recall estimates above 50\%.}
LLM-DetectAIve leads with 72.5\% recall, followed by Desklib Academic (64.0\%) and Desklib General (50.1\%). Among training-free methods, the two highest scores come from revision-based detectors. GECScore (40.3\%) and Revise-Detect (34.6\%) both outperform Binoculars (11.3\%) and Fast-DetectGPT (11.2\%) by more than 20 percentage points.

\paragraph{Recall varies with both generator and writing task.}
For 22 of 27 detectors, pooled recall is lower on frontier-scale generators than on compact ones. We also distinguish \emph{source-grounded} tasks (Direct Rewrite and Notes), which supply the paragraph or its technical content, from \emph{open-ended} tasks (Continuation and Topic), which supply an opening sentence or a topic and paragraph role. For 20 of 27 detectors, both source-grounded tasks have lower recall than either open-ended task, a pattern that remains consistent across the benchmark (Table~\ref{tab:drafts}).

\subsection{Robustness Under Humanization Attacks}
\paragraph{Humanization lowers recall even for strong detectors.}
Recall falls in 96 of 162 detector--humanizer pairs (Table~\ref{tab:leaderboard}). Among the eight detectors with at least 30\% baseline recall, humanization lowers recall in 36 of 48 pairs. The mean decline across all 48 pairs is 12.2 percentage points.

\begin{figure*}[!t]
\centering\includegraphics[width=\textwidth]{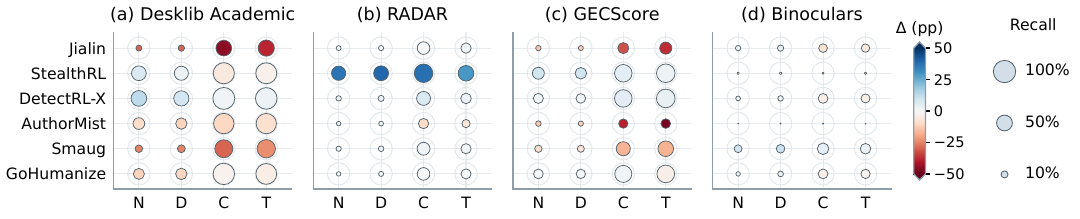}
\caption{Recall after humanization (bubble area) and change from baseline in percentage points (color). N, D, C, and T denote Notes, Direct Rewrite, Continuation, and Topic.}\label{fig:attacktasks}
\end{figure*}

\paragraph{Attack effectiveness depends on the writing task and detector.}
Figure~\ref{fig:attacktasks} shows that the largest recall losses occur on different tasks for different humanizers. Even the direction of the effect can reverse across detectors. For example, StealthRL raises RADAR's recall and lowers Binoculars' recall on every task.

\paragraph{High initial recall does not guarantee robustness.}
LLM-DetectAIve leads on $\mathcal P$ with 73.7\% initial recall. It flags all six rewrites for 5.0\% of $\mathcal P$ and 6.4\% of the generations it initially detects. RepreGuard achieves the highest joint recall at 22.1\% (Table~\ref{tab:leaderboard}). Every detector therefore misses at least one rewrite for over three quarters of the generations in $\mathcal P$.

%% file: tables/leaderboard.tex
\begin{table*}[t]
\input{tables/attack_table_body}
\caption{Recall (\%) at 5\% human FPR on 29,651 AI generations and their rewrites. $\Delta$ measures change from baseline (pp). \emph{All six} requires detection of every rewrite. We count decreases before rounding.}\label{tab:leaderboard}
\end{table*}

%% file: tables/attack_table_body.tex
\centering
\fontsize{7.5}{9.3}\selectfont
\setlength{\tabcolsep}{0pt}\renewcommand{\arraystretch}{1.07}
\begin{tabular}{@{}C{123pt}@{\hspace{3pt}}C{21pt}@{\hspace{3pt}}C{21pt}C{22pt}@{\hspace{2pt}}C{21pt}C{22pt}@{\hspace{2pt}}C{21pt}C{22pt}@{\hspace{2pt}}C{21pt}C{22pt}@{\hspace{2pt}}C{21pt}C{22pt}@{\hspace{2pt}}C{21pt}C{22pt}@{\hspace{3pt}}C{23pt}@{}}\toprule
\multirow{2}{*}{\textbf{Detector}} & \textbf{Base} & \multicolumn{2}{c}{\textbf{Jialin}} & \multicolumn{2}{c}{\textbf{StealthRL}} & \multicolumn{2}{c}{\textbf{DetectRL-X}} & \multicolumn{2}{c}{\textbf{AuthorMist}} & \multicolumn{2}{c}{\textbf{Smaug}} & \multicolumn{2}{c}{\textbf{GoHumanize}} & \textbf{Joint}\\
\cmidrule(lr){3-4}\cmidrule(lr){5-6}\cmidrule(lr){7-8}\cmidrule(lr){9-10}\cmidrule(lr){11-12}\cmidrule(lr){13-14}\cmidrule(l){15-15}
 & TPR & TPR & $\Delta$ & TPR & $\Delta$ & TPR & $\Delta$ & TPR & $\Delta$ & TPR & $\Delta$ & TPR & $\Delta$ & All six\\
\midrule
\addlinespace[3pt]\rowcolor{TableGroup}\multicolumn{15}{c}{\strut\color{TableTrained}\bfseries\scshape Training-based (15)}\\\addlinespace[2pt]
\detectorref{Desklib Academic}{desklib_academic} & \cellcolor[HTML]{76A3C3}63.9 & \cellcolor[HTML]{BFBFBF}28.8 & \cellcolor[HTML]{E9B5A0}$-35.1$ & \cellcolor[HTML]{76A3C3}64.5 & \cellcolor[HTML]{FAFCFD}$+0.7$ & \cellcolor[HTML]{73A1C2}70.7 & \cellcolor[HTML]{D2E2ED}$+6.9$ & \cellcolor[HTML]{BFBFBF}54.3 & \cellcolor[HTML]{F3D8CC}$-9.6$ & \cellcolor[HTML]{BFBFBF}38.5 & \cellcolor[HTML]{ECBEAB}$-25.4$ & \cellcolor[HTML]{BFBFBF}56.7 & \cellcolor[HTML]{F5DFD5}$-7.2$ & \cellcolor[HTML]{9ABBD3}20.8\\
\detectorref{Desklib General}{desklib} & \cellcolor[HTML]{7EA8C7}50.7 & \cellcolor[HTML]{A3C1D7}15.4 & \cellcolor[HTML]{E9B49F}$-35.3$ & \cellcolor[HTML]{84ACC9}41.5 & \cellcolor[HTML]{F4D9CE}$-9.2$ & \cellcolor[HTML]{79A4C4}59.6 & \cellcolor[HTML]{CADCE9}$+8.9$ & \cellcolor[HTML]{8DB2CD}31.1 & \cellcolor[HTML]{EEC5B4}$-19.6$ & \cellcolor[HTML]{96B8D1}23.4 & \cellcolor[HTML]{EBBCA9}$-27.3$ & \cellcolor[HTML]{87AECB}37.6 & \cellcolor[HTML]{F1D0C2}$-13.1$ & \cellcolor[HTML]{BAD0E1}7.3\\
\detectorref{DeBERTa-ConPara}{conpara} & \cellcolor[HTML]{80A9C8}47.3 & \cellcolor[HTML]{99BAD2}21.7 & \cellcolor[HTML]{ECBDAB}$-25.6$ & \cellcolor[HTML]{85ADCA}40.7 & \cellcolor[HTML]{F6E0D8}$-6.6$ & \cellcolor[HTML]{76A3C3}63.8 & \cellcolor[HTML]{B3CDE0}$+16.6$ & \cellcolor[HTML]{92B5CF}27.1 & \cellcolor[HTML]{EEC4B3}$-20.1$ & \cellcolor[HTML]{8BB1CC}33.8 & \cellcolor[HTML]{F1CFC1}$-13.5$ & \cellcolor[HTML]{8AB0CC}34.9 & \cellcolor[HTML]{F1D1C4}$-12.4$ & \cellcolor[HTML]{BCD1E1}6.9\\
\detectorref{MAGE Longformer}{mage} & \cellcolor[HTML]{97B9D1}23.2 & \cellcolor[HTML]{B1CBDD}9.8 & \cellcolor[HTML]{F1CFC1}$-13.4$ & \cellcolor[HTML]{AAC5DA}12.6 & \cellcolor[HTML]{F3D5C9}$-10.6$ & \cellcolor[HTML]{92B6D0}26.7 & \cellcolor[HTML]{E5EEF4}$+3.5$ & \cellcolor[HTML]{7DA7C6}52.9 & \cellcolor[HTML]{9DBFD7}$+29.7$ & \cellcolor[HTML]{ABC6DA}12.0 & \cellcolor[HTML]{F2D4C7}$-11.2$ & \cellcolor[HTML]{A3C1D7}15.8 & \cellcolor[HTML]{F5DED5}$-7.3$ & \cellcolor[HTML]{E8EFF5}1.0\\
\detectorref{RADAR}{radar} & \cellcolor[HTML]{A5C2D8}14.6 & \cellcolor[HTML]{A3C1D7}15.7 & \cellcolor[HTML]{F7FAFC}$+1.1$ & \cellcolor[HTML]{7EA8C7}50.4 & \cellcolor[HTML]{95BAD4}$+35.8$ & \cellcolor[HTML]{9EBDD5}18.4 & \cellcolor[HTML]{E3EDF4}$+3.8$ & \cellcolor[HTML]{AEC9DC}10.8 & \cellcolor[HTML]{F9EBE6}$-3.8$ & \cellcolor[HTML]{A2C0D6}16.2 & \cellcolor[HTML]{F2F7FA}$+1.6$ & \cellcolor[HTML]{A4C2D7}15.1 & \cellcolor[HTML]{FBFCFD}$+0.5$ & \cellcolor[HTML]{BCD2E2}6.8\\
\detectorref{HC3 RoBERTa}{hc3} & \cellcolor[HTML]{CADBE8}4.0 & \cellcolor[HTML]{B9D0E0}7.6 & \cellcolor[HTML]{E5EEF4}$+3.6$ & \cellcolor[HTML]{E8EFF5}1.0 & \cellcolor[HTML]{FAEFEB}$-3.0$ & \cellcolor[HTML]{C7D9E6}4.5 & \cellcolor[HTML]{FBFCFD}$+0.6$ & \cellcolor[HTML]{D9E6EF}2.2 & \cellcolor[HTML]{FCF5F2}$-1.8$ & \cellcolor[HTML]{B3CCDE}9.1 & \cellcolor[HTML]{DBE8F0}$+5.1$ & \cellcolor[HTML]{C4D7E5}5.0 & \cellcolor[HTML]{F7FAFC}$+1.0$ & \cellcolor[HTML]{FEFFFF}0.0\\
\detectorref{OpenAI RoBERTa}{solaiman2019} & \cellcolor[HTML]{D5E3ED}2.6 & \cellcolor[HTML]{ACC7DB}11.5 & \cellcolor[HTML]{CADCE9}$+8.9$ & \cellcolor[HTML]{D8E4EE}2.3 & \cellcolor[HTML]{FFFEFD}$-0.3$ & \cellcolor[HTML]{E1EBF2}1.5 & \cellcolor[HTML]{FDF9F7}$-1.1$ & \cellcolor[HTML]{D0DFEB}3.2 & \cellcolor[HTML]{FBFCFD}$+0.6$ & \cellcolor[HTML]{B1CADD}9.9 & \cellcolor[HTML]{D1E1EC}$+7.3$ & \cellcolor[HTML]{CEDEE9}3.5 & \cellcolor[HTML]{F8FAFC}$+0.9$ & \cellcolor[HTML]{FEFEFF}0.0\\
\detectorref{PAWN++}{wattle} & \cellcolor[HTML]{ABC6DA}12.0 & \cellcolor[HTML]{C9DAE7}4.3 & \cellcolor[HTML]{F5DDD3}$-7.7$ & \cellcolor[HTML]{A7C3D8}13.9 & \cellcolor[HTML]{F0F5F9}$+1.9$ & \cellcolor[HTML]{AEC8DC}10.8 & \cellcolor[HTML]{FDF8F6}$-1.2$ & \cellcolor[HTML]{CEDEE9}3.5 & \cellcolor[HTML]{F4DAD0}$-8.5$ & \cellcolor[HTML]{BAD0E1}7.2 & \cellcolor[HTML]{F8E7E0}$-4.8$ & \cellcolor[HTML]{B9D0E0}7.5 & \cellcolor[HTML]{F8E8E2}$-4.5$ & \cellcolor[HTML]{FCFDFE}0.1\\
\detectorref{BiScope}{biscope} & \cellcolor[HTML]{BBD1E1}7.0 & \cellcolor[HTML]{D2E0EB}3.0 & \cellcolor[HTML]{F9EAE5}$-4.0$ & \cellcolor[HTML]{A3C1D7}15.8 & \cellcolor[HTML]{CADDE9}$+8.8$ & \cellcolor[HTML]{BFD4E3}6.1 & \cellcolor[HTML]{FDFAF8}$-0.9$ & \cellcolor[HTML]{DCE7F0}1.9 & \cellcolor[HTML]{F8E6DF}$-5.1$ & \cellcolor[HTML]{C4D7E5}5.1 & \cellcolor[HTML]{FCF4F1}$-1.9$ & \cellcolor[HTML]{BED3E3}6.2 & \cellcolor[HTML]{FEFBFA}$-0.8$ & \cellcolor[HTML]{FCFDFD}0.1\\
\detectorref{MPU}{mpu} & \cellcolor[HTML]{ACC7DB}11.5 & \cellcolor[HTML]{B0CADD}10.1 & \cellcolor[HTML]{FDF7F5}$-1.4$ & \cellcolor[HTML]{EAF1F6}0.9 & \cellcolor[HTML]{F3D5C9}$-10.6$ & \cellcolor[HTML]{A5C3D8}14.4 & \cellcolor[HTML]{E9F0F6}$+3.0$ & \cellcolor[HTML]{D6E4ED}2.5 & \cellcolor[HTML]{F4D9CE}$-9.0$ & \cellcolor[HTML]{9EBED5}18.2 & \cellcolor[HTML]{D3E2ED}$+6.8$ & \cellcolor[HTML]{AEC9DC}10.7 & \cellcolor[HTML]{FEFBFA}$-0.7$ & \cellcolor[HTML]{FDFEFE}0.1\\
\detectorref{T5Sentinel}{t5sentinel} & \cellcolor[HTML]{8CB1CD}32.6 & \cellcolor[HTML]{AAC5DA}12.6 & \cellcolor[HTML]{EEC4B4}$-20.0$ & \cellcolor[HTML]{7BA6C5}55.6 & \cellcolor[HTML]{A7C5DB}$+23.1$ & \cellcolor[HTML]{7CA7C6}53.1 & \cellcolor[HTML]{ABC8DD}$+20.6$ & \cellcolor[HTML]{AEC8DC}10.8 & \cellcolor[HTML]{EDC2B1}$-21.8$ & \cellcolor[HTML]{A2C0D6}16.4 & \cellcolor[HTML]{EFCABB}$-16.2$ & \cellcolor[HTML]{9CBCD4}19.9 & \cellcolor[HTML]{F1D0C3}$-12.7$ & \cellcolor[HTML]{F5F8FB}0.4\\
\detectorref{LLM-DetectAIve}{detectaive} & \cellcolor[HTML]{BFBFBF}73.7 & \cellcolor[HTML]{9ABBD3}20.8 & \cellcolor[HTML]{E8B19B}$-52.9$ & \cellcolor[HTML]{BFBFBF}72.6 & \cellcolor[HTML]{FDF9F7}$-1.1$ & \cellcolor[HTML]{BFBFBF}86.8 & \cellcolor[HTML]{BCD3E4}$+13.1$ & \cellcolor[HTML]{A4C1D7}15.4 & \cellcolor[HTML]{E8B19B}$-58.3$ & \cellcolor[HTML]{94B7D0}25.5 & \cellcolor[HTML]{E8B19B}$-48.2$ & \cellcolor[HTML]{7BA6C5}54.9 & \cellcolor[HTML]{EEC6B6}$-18.8$ & \cellcolor[HTML]{C4D7E5}5.0\\
\detectorref{LLMDet}{llmdet} & \cellcolor[HTML]{DFEAF1}1.6 & \cellcolor[HTML]{C5D8E6}4.8 & \cellcolor[HTML]{E7EFF5}$+3.2$ & \cellcolor[HTML]{EEF4F8}0.7 & \cellcolor[HTML]{FDFAF8}$-1.0$ & \cellcolor[HTML]{DEE8F0}1.8 & \cellcolor[HTML]{FEFEFF}$+0.1$ & \cellcolor[HTML]{F2F7FA}0.5 & \cellcolor[HTML]{FDF9F7}$-1.2$ & \cellcolor[HTML]{C2D6E4}5.5 & \cellcolor[HTML]{E3ECF3}$+3.9$ & \cellcolor[HTML]{DAE6EF}2.1 & \cellcolor[HTML]{FBFCFD}$+0.5$ & \cellcolor[HTML]{FFFFFF}0.0\\
\detectorref{RepreGuard}{repreguard} & \cellcolor[HTML]{84ACC9}42.2 & \cellcolor[HTML]{91B5CF}27.6 & \cellcolor[HTML]{F0CDBE}$-14.6$ & \cellcolor[HTML]{86ADCA}39.9 & \cellcolor[HTML]{FBF3EF}$-2.3$ & \cellcolor[HTML]{80A9C8}47.1 & \cellcolor[HTML]{DDE9F1}$+4.9$ & \cellcolor[HTML]{8BB1CC}33.7 & \cellcolor[HTML]{F4DBD0}$-8.5$ & \cellcolor[HTML]{90B4CE}29.1 & \cellcolor[HTML]{F1CFC2}$-13.1$ & \cellcolor[HTML]{8BB1CC}33.2 & \cellcolor[HTML]{F4D9CE}$-9.0$ & \cellcolor[HTML]{BFBFBF}22.1\\
\detectorref{MoSEs (LR)}{moses} & \cellcolor[HTML]{C8DAE7}4.3 & \cellcolor[HTML]{C8DAE7}4.4 & \cellcolor[HTML]{FEFFFF}$+0.1$ & \cellcolor[HTML]{D9E5EE}2.2 & \cellcolor[HTML]{FCF3F0}$-2.1$ & \cellcolor[HTML]{D1E0EB}3.0 & \cellcolor[HTML]{FDF8F6}$-1.3$ & \cellcolor[HTML]{FDFEFE}0.0 & \cellcolor[HTML]{F9E9E3}$-4.3$ & \cellcolor[HTML]{B4CDDE}8.8 & \cellcolor[HTML]{DFEAF2}$+4.5$ & \cellcolor[HTML]{BDD2E2}6.6 & \cellcolor[HTML]{EEF4F8}$+2.3$ & \cellcolor[HTML]{FFFFFF}0.0\\
\addlinespace[3pt]\rowcolor{TableGroup}\multicolumn{15}{c}{\strut\color{TableFree}\bfseries\scshape Training-free scores (12)}\\\addlinespace[2pt]
\detectorref{Fast-DetectGPT}{fast} & \cellcolor[HTML]{ACC7DB}11.8 & \cellcolor[HTML]{ADC8DB}11.3 & \cellcolor[HTML]{FEFCFC}$-0.5$ & \cellcolor[HTML]{F9FBFD}0.2 & \cellcolor[HTML]{F2D3C6}$-11.6$ & \cellcolor[HTML]{AEC9DC}10.7 & \cellcolor[HTML]{FDF9F8}$-1.0$ & \cellcolor[HTML]{FBFCFD}0.1 & \cellcolor[HTML]{F2D3C6}$-11.7$ & \cellcolor[HTML]{9BBCD3}20.1 & \cellcolor[HTML]{CCDEEA}$+8.4$ & \cellcolor[HTML]{AEC8DC}10.9 & \cellcolor[HTML]{FDFAF8}$-0.9$ & \cellcolor[HTML]{FFFFFF}0.0\\
\detectorref{Binoculars}{binoculars} & \cellcolor[HTML]{ABC6DA}11.9 & \cellcolor[HTML]{AFC9DC}10.6 & \cellcolor[HTML]{FDF8F6}$-1.3$ & \cellcolor[HTML]{EBF2F6}0.8 & \cellcolor[HTML]{F2D4C8}$-11.1$ & \cellcolor[HTML]{ADC7DB}11.4 & \cellcolor[HTML]{FEFCFC}$-0.5$ & \cellcolor[HTML]{FAFBFD}0.2 & \cellcolor[HTML]{F2D2C6}$-11.7$ & \cellcolor[HTML]{9DBDD4}19.1 & \cellcolor[HTML]{D1E1EC}$+7.2$ & \cellcolor[HTML]{ACC7DB}11.7 & \cellcolor[HTML]{FFFEFE}$-0.2$ & \cellcolor[HTML]{FEFFFF}0.0\\
\detectorref{Log-Likelihood}{solaiman2019} & \cellcolor[HTML]{E4EDF3}1.3 & \cellcolor[HTML]{E5EEF4}1.2 & \cellcolor[HTML]{FFFFFE}$-0.1$ & \cellcolor[HTML]{ECF2F7}0.8 & \cellcolor[HTML]{FEFCFB}$-0.5$ & \cellcolor[HTML]{DAE6EF}2.1 & \cellcolor[HTML]{F9FBFD}$+0.8$ & \cellcolor[HTML]{EFF4F8}0.6 & \cellcolor[HTML]{FEFBFA}$-0.7$ & \cellcolor[HTML]{E1EBF2}1.5 & \cellcolor[HTML]{FDFEFE}$+0.2$ & \cellcolor[HTML]{E0EAF1}1.6 & \cellcolor[HTML]{FDFDFE}$+0.3$ & \cellcolor[HTML]{FAFBFD}0.2\\
\detectorref{Log-Rank}{lrr} & \cellcolor[HTML]{E4EDF3}1.3 & \cellcolor[HTML]{E5EDF4}1.2 & \cellcolor[HTML]{FFFFFF}$0.0$ & \cellcolor[HTML]{EDF3F7}0.7 & \cellcolor[HTML]{FEFCFB}$-0.5$ & \cellcolor[HTML]{DDE8F0}1.9 & \cellcolor[HTML]{FAFCFD}$+0.6$ & \cellcolor[HTML]{F0F5F8}0.6 & \cellcolor[HTML]{FEFBFA}$-0.7$ & \cellcolor[HTML]{E0EAF2}1.5 & \cellcolor[HTML]{FDFDFE}$+0.3$ & \cellcolor[HTML]{E2EBF2}1.5 & \cellcolor[HTML]{FDFEFE}$+0.2$ & \cellcolor[HTML]{FAFBFD}0.2\\
\detectorref{DetectLLM-LRR}{lrr} & \cellcolor[HTML]{E1EBF2}1.5 & \cellcolor[HTML]{DEE9F1}1.7 & \cellcolor[HTML]{FDFEFE}$+0.2$ & \cellcolor[HTML]{EEF4F8}0.7 & \cellcolor[HTML]{FEFAF9}$-0.8$ & \cellcolor[HTML]{DFE9F1}1.7 & \cellcolor[HTML]{FEFEFE}$+0.2$ & \cellcolor[HTML]{EDF3F7}0.7 & \cellcolor[HTML]{FEFBF9}$-0.8$ & \cellcolor[HTML]{D7E4EE}2.4 & \cellcolor[HTML]{F8FAFC}$+0.9$ & \cellcolor[HTML]{E0EAF2}1.5 & \cellcolor[HTML]{FFFFFF}$+0.1$ & \cellcolor[HTML]{FAFBFD}0.2\\
\detectorref{Entropy}{gltr} & \cellcolor[HTML]{A1C0D6}16.6 & \cellcolor[HTML]{9BBBD3}20.5 & \cellcolor[HTML]{E3ECF3}$+3.9$ & \cellcolor[HTML]{86ADCA}39.9 & \cellcolor[HTML]{A6C5DB}$+23.3$ & \cellcolor[HTML]{A7C3D8}13.9 & \cellcolor[HTML]{FBF0EC}$-2.8$ & \cellcolor[HTML]{93B6D0}26.5 & \cellcolor[HTML]{C6DAE8}$+9.9$ & \cellcolor[HTML]{AAC5DA}12.6 & \cellcolor[HTML]{F9EAE4}$-4.1$ & \cellcolor[HTML]{9FBED5}17.7 & \cellcolor[HTML]{F7FAFC}$+1.0$ & \cellcolor[HTML]{C4D7E5}5.0\\
\detectorref{Rank}{gltr} & \cellcolor[HTML]{DBE6EF}2.0 & \cellcolor[HTML]{D9E5EE}2.2 & \cellcolor[HTML]{FEFEFF}$+0.1$ & \cellcolor[HTML]{EAF1F6}0.9 & \cellcolor[HTML]{FDF9F7}$-1.1$ & \cellcolor[HTML]{D8E5EE}2.2 & \cellcolor[HTML]{FDFEFE}$+0.2$ & \cellcolor[HTML]{E7EFF5}1.1 & \cellcolor[HTML]{FDFAF8}$-1.0$ & \cellcolor[HTML]{D4E2EC}2.8 & \cellcolor[HTML]{F9FBFD}$+0.7$ & \cellcolor[HTML]{DAE6EF}2.1 & \cellcolor[HTML]{FEFFFF}$+0.1$ & \cellcolor[HTML]{FDFDFE}0.1\\
\detectorref{Lastde++}{lastde} & \cellcolor[HTML]{AFC9DC}10.6 & \cellcolor[HTML]{B7CFE0}7.9 & \cellcolor[HTML]{FBF1ED}$-2.6$ & \cellcolor[HTML]{FCFDFD}0.1 & \cellcolor[HTML]{F3D5CA}$-10.4$ & \cellcolor[HTML]{BBD1E1}7.0 & \cellcolor[HTML]{F9ECE7}$-3.6$ & \cellcolor[HTML]{FCFDFE}0.1 & \cellcolor[HTML]{F3D5CA}$-10.5$ & \cellcolor[HTML]{A3C1D7}15.5 & \cellcolor[HTML]{DDE8F1}$+4.9$ & \cellcolor[HTML]{B4CCDE}8.9 & \cellcolor[HTML]{FCF6F3}$-1.6$ & \cellcolor[HTML]{FFFFFF}0.0\\
\detectorref{GECScore}{gec} & \cellcolor[HTML]{86ADCA}39.3 & \cellcolor[HTML]{A2C0D6}16.0 & \cellcolor[HTML]{ECC0AE}$-23.2$ & \cellcolor[HTML]{81AAC8}46.2 & \cellcolor[HTML]{D2E2ED}$+6.9$ & \cellcolor[HTML]{84ACC9}42.2 & \cellcolor[HTML]{E9F1F6}$+2.9$ & \cellcolor[HTML]{ACC7DB}11.8 & \cellcolor[HTML]{EBBBA8}$-27.5$ & \cellcolor[HTML]{92B5CF}27.0 & \cellcolor[HTML]{F2D1C4}$-12.2$ & \cellcolor[HTML]{86ADCA}39.0 & \cellcolor[HTML]{FFFDFD}$-0.3$ & \cellcolor[HTML]{E4EDF3}1.3\\
\detectorref{Revise-Detect}{revisedetect} & \cellcolor[HTML]{8AB0CC}35.0 & \cellcolor[HTML]{C3D6E5}5.3 & \cellcolor[HTML]{EAB9A6}$-29.8$ & \cellcolor[HTML]{9ABBD3}21.0 & \cellcolor[HTML]{F0CEC0}$-14.1$ & \cellcolor[HTML]{7DA7C6}52.4 & \cellcolor[HTML]{B1CCDF}$+17.3$ & \cellcolor[HTML]{BDD2E2}6.6 & \cellcolor[HTML]{EBBAA7}$-28.4$ & \cellcolor[HTML]{A6C3D8}14.1 & \cellcolor[HTML]{EDC3B2}$-21.0$ & \cellcolor[HTML]{86ADCA}39.5 & \cellcolor[HTML]{DFEAF2}$+4.5$ & \cellcolor[HTML]{F6F9FB}0.3\\
\detectorref{ZipPy}{zippy} & \cellcolor[HTML]{C4D7E5}5.0 & \cellcolor[HTML]{A8C4D9}13.4 & \cellcolor[HTML]{CCDEEA}$+8.3$ & \cellcolor[HTML]{FAFCFD}0.2 & \cellcolor[HTML]{F8E7E0}$-4.8$ & \cellcolor[HTML]{C7D9E7}4.5 & \cellcolor[HTML]{FEFCFB}$-0.5$ & \cellcolor[HTML]{E8F0F5}1.0 & \cellcolor[HTML]{F9EAE5}$-4.0$ & \cellcolor[HTML]{A2C0D6}16.2 & \cellcolor[HTML]{C2D7E6}$+11.2$ & \cellcolor[HTML]{CCDCE9}3.8 & \cellcolor[HTML]{FDF8F6}$-1.2$ & \cellcolor[HTML]{FDFEFE}0.1\\
\detectorref{PHD}{phd} & \cellcolor[HTML]{E9F0F5}1.0 & \cellcolor[HTML]{E0EAF1}1.6 & \cellcolor[HTML]{FAFCFD}$+0.6$ & \cellcolor[HTML]{C4D7E5}5.1 & \cellcolor[HTML]{E1ECF3}$+4.1$ & \cellcolor[HTML]{E6EEF4}1.1 & \cellcolor[HTML]{FEFEFE}$+0.2$ & \cellcolor[HTML]{EDF3F7}0.7 & \cellcolor[HTML]{FFFEFD}$-0.2$ & \cellcolor[HTML]{E7EEF4}1.1 & \cellcolor[HTML]{FEFEFF}$+0.1$ & \cellcolor[HTML]{E5EDF4}1.2 & \cellcolor[HTML]{FDFEFE}$+0.3$ & \cellcolor[HTML]{FCFDFE}0.1\\
\bottomrule\end{tabular}
\par\smallskip
{\fontsize{7.2}{8.5}\selectfont\setlength{\fboxsep}{1.2pt}
Recall (\%)\enspace \colorbox[HTML]{FFFFFF}{\makebox[15pt][c]{\strut $0$}}
\colorbox[HTML]{E8F0F5}{\makebox[15pt][c]{\strut $1$}}
\colorbox[HTML]{C4D7E5}{\makebox[15pt][c]{\strut $5$}}
\colorbox[HTML]{B1CADD}{\makebox[15pt][c]{\strut $10$}}
\colorbox[HTML]{9BBCD3}{\makebox[15pt][c]{\strut $20$}}
\colorbox[HTML]{85ADCA}{\makebox[15pt][c]{\strut $40$}}
\colorbox[HTML]{74A1C2}{\makebox[15pt][c]{\strut $70$}}
\colorbox[HTML]{6899BD}{\makebox[15pt][c]{\strut $100$}}\quad $\Delta$ (pp)\enspace \colorbox[HTML]{E8B19B}{\makebox[15pt][c]{\strut $-40$}}
\colorbox[HTML]{F3D6CB}{\makebox[15pt][c]{\strut $-10$}}
\colorbox[HTML]{FDF9F8}{\makebox[15pt][c]{\strut $-1$}}
\colorbox[HTML]{FFFFFF}{\makebox[15pt][c]{\strut $0$}}
\colorbox[HTML]{F7FAFC}{\makebox[15pt][c]{\strut $+1$}}
\colorbox[HTML]{C6DAE8}{\makebox[15pt][c]{\strut $+10$}}
\colorbox[HTML]{91B7D2}{\makebox[15pt][c]{\strut $+40$}}\quad\colorbox[HTML]{BFBFBF}{\strut Column best}
\par}

%% file: sections/05_diagnostic_analysis.tex
\setcounter{topnumber}{1}
\section{Diagnostic Analysis}\label{sec:analysis}

\begin{figure}[!t]
\centering\includegraphics[width=\columnwidth]{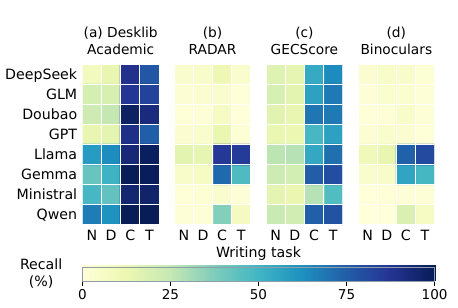}
\caption{Generator--task recall at 5\% FPR. N, D, C, and T denote Notes, Direct Rewrite, Continuation, and Topic.}\label{fig:routes}
\end{figure}

\subsection{The Detection Gap Between Writing Tasks}\label{sec:source_effects}
Most detectors exhibit lower recall on source-grounded tasks than on open-ended tasks (Table~\ref{tab:drafts}, Figure~\ref{fig:routes}). We examine what source-grounded generations retain from their human sources and whether these features predict detection.

\begin{table}[!b]
\centering\scriptsize\setlength{\tabcolsep}{3.0pt}
\begin{tabular}{@{}lccccc@{}}\toprule
\textbf{Pairing} & \textbf{Acad.} & \textbf{RepreG.} & \textbf{GEC} & \textbf{ConPara} & \textbf{RADAR} \\\midrule
All blocks (7,997) & $+57.2$ & $+50.1$ & $+40.0$ & $+27.8$ & $+24.7$ \\
$\pm 10\%$ words (3,442) & $+57.0$ & $+52.7$ & $+43.5$ & $+28.9$ & $+29.9$ \\
\bottomrule\end{tabular}
\vspace{-4pt}
\caption{Continuation--Direct recall gap (pp) before vs.\ after $\pm 10\%$ word-count matching.}\label{tab:len_match}
\end{table}

\subsubsection{Linguistic Differences Across Writing Tasks}

\paragraph{Source-grounded generations retain human wording and sentence structure.}
We compare Continuation and Direct Rewrite within each source--generator pair. Restricting the comparison to texts that differ in word count by at most 10\% leaves the recall gap largely unchanged (Table~\ref{tab:len_match}).

We measure shared wording by 4-gram overlap. To compare sentence structure without using the words themselves, we use Stanza \citep{stanza} to extract POS trigrams, dependency patterns, and constituency templates. Structural inheritance measures excess similarity to the source over other human paragraphs matched by field, section, and length (Appendix~\ref{app:linguistic}). Table~\ref{tab:source_inheritance} shows that source-grounded generations retain more of their source's wording and sentence structure than open-ended generations.

\input{tables/linguistic_inheritance}

\begin{figure}[t]
\centering\includegraphics[width=\columnwidth]{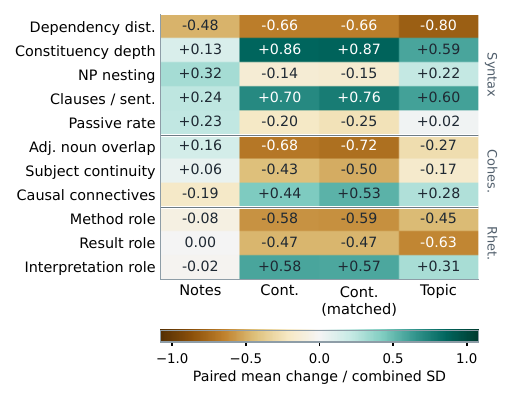}
\caption{Standardized mean differences from Direct Rewrite across 7,997 source--generator pairs. Matched Continuation uses 3,442 pairs within 10\% in word count.}\label{fig:linguistic_tasks}
\end{figure}

\begin{figure*}[!t]
\centering\includegraphics[width=\textwidth]{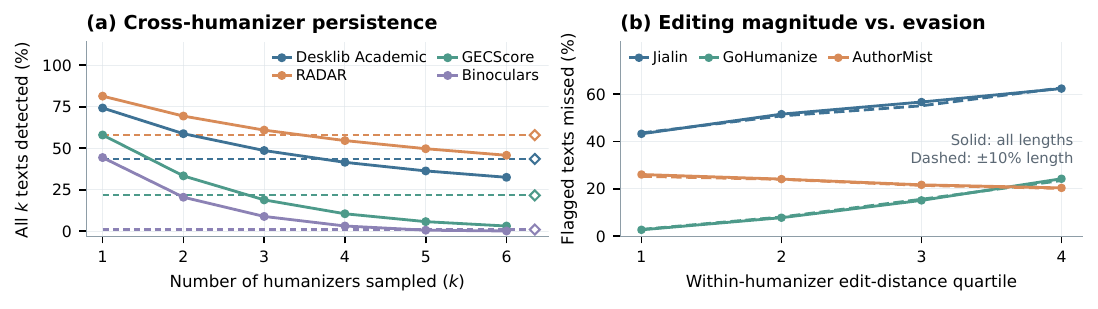}
\caption{(a) Among initially flagged passages, solid lines show detection of all $k$ rewrites averaged over subsets. Dashed lines mark detection under each detector's strongest single humanizer. (b) Desklib Academic escape rates by edit-distance quartile, adjusted for task and initial score. Dashed lines indicate length matching ($\pm10\%$).}\label{fig:persistence}
\end{figure*}

\paragraph{Sentence complexity and paragraph organization vary by task.}
Within each source--generator pair, we compare sentence complexity, entity continuity \citep{entitygrid}, and automatically annotated rhetorical roles across tasks. Figure~\ref{fig:linguistic_tasks} shows that continuations use more clauses per sentence and devote a larger share of sentences to interpretation than direct rewrites. Both differences persist after matching for length. We hypothesize that these syntactic and discourse features also predict which AI generations detectors flag.

\begin{figure}[t]
\centering\includegraphics[width=\columnwidth]{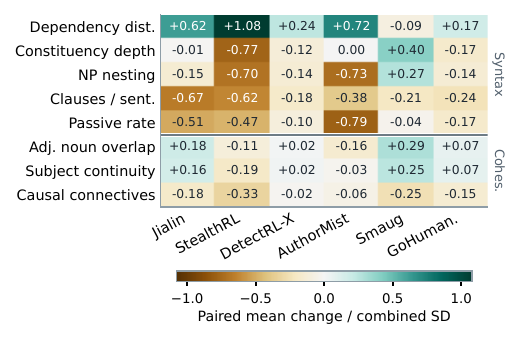}
\caption{Standardized mean differences between humanized texts and their AI generations. We compare all six humanizers on the same 29,651 AI generations.}\label{fig:linguistic_humanizers}
\end{figure}

\subsubsection{Syntax and Discourse Predict Detector Decisions}

To test this hypothesis, we fit a separate ridge regression to predict each detector's binary decisions. The baseline includes surface features such as source 4-gram overlap and controls for length, generator, task, discipline, and manuscript section. We add syntax and discourse features separately and compare Brier scores on held-out papers. Lower scores indicate more accurate predictions.

Table~\ref{tab:linguistic_main} shows that syntax reduces prediction error for 20 of 27 detectors and discourse for 19, using simultaneous 95\% intervals. Both feature groups help predict detector decisions beyond shared wording.

\input{tables/linguistic_main}

\begin{figure*}[!t]
\centering\includegraphics[width=\textwidth]{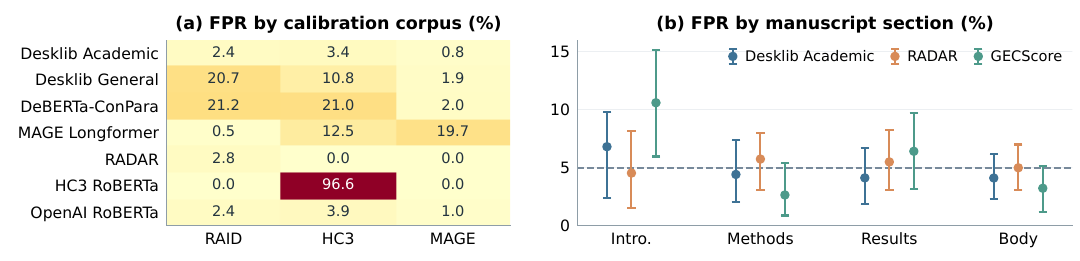}
\caption{Human FPR by (a) external calibration corpus and (b) section under in-domain calibration. The dashed line marks 5\%. Bars show 95\% paper-bootstrap intervals.}\label{fig:calibration}
\end{figure*}

\subsection{How Humanization Changes Detection}\label{sec:persistence}

To explain the low joint recall (Table~\ref{tab:leaderboard}), we examine which rewrites evade detection and whether humanizers succeed on the same passages.

\subsubsection{Which Rewrites Evade Detection?}\label{sec:rewrite_evasion}

\paragraph{Edit distance alone is an unreliable predictor of evasion.}
We count a rewrite as an \emph{escape} when the detector flags the original AI generation but misses the rewrite. For each humanizer, we compare escape rates across quartiles of normalized word-level edit distance, adjusting for writing task and initial detector score. Figure~\ref{fig:persistence}b shows that, for Desklib Academic, escape rates rise with edit distance for some humanizers and fall for others. This pattern persists after length matching.

\paragraph{Humanizers change sentence structure in different ways.}
We compare each humanized text with its original AI generation. Figure~\ref{fig:linguistic_humanizers} shows that humanizers differ in how much they reduce passive voice and whether they simplify or deepen noun-phrase nesting. We hypothesize that the structure of a rewrite helps predict evasion even when the humanizer and original detector score are known.

\paragraph{Syntax and discourse predict escape.}
We adapt the regression in Section~\ref{sec:source_effects} to predict escape among rewrites of initially flagged AI generations. We include humanizer identity and the original detector score in the baseline. With the same simultaneous intervals, prediction error falls for 16 detectors with syntax and 11 with discourse (Table~\ref{tab:linguistic_main}). While larger edits do not consistently increase evasion, the structure of a rewrite helps predict which passages escape detection.

\subsubsection{Detection Across Multiple Humanizers}

For each detector, we consider only generations in $\mathcal{P}$ that it initially flags. Figure~\ref{fig:persistence}a shows the fraction for which all $k$ rewrites remain detectable, averaged over all subsets of $k$ humanizers. For all four detectors, over half the decline from one to six tools occurs by the third tool.

With detector feedback, a user can select any rewrite that escapes. Relative to the best single tool for each detector, this raises the escape rate by a median of 11.1 pp across 27 detectors. On 512 sampled generations, we repeat the comparison for the eight detectors with at least 30\% initial recall on $\mathcal P$. Their median gain is 12.2 pp overall and 17.0 pp when the missed rewrite must also pass a model-based fidelity check (Appendix~\ref{app:fidelity}).

\setcounter{topnumber}{2}
\subsection{Benchmark Design and Evaluation Protocol}\label{sec:controls}\label{sec:calibration}

The comparisons in Section~\ref{sec:experiments} use a single threshold per detector calibrated on full human paragraphs. We examine how the choice of human references changes measured recall and whether a 5\% false-positive budget holds across corpora and manuscript sections.

\paragraph{Match human references to the writing task.}
In Continuation, the detector sees only the completion. Following \citet{wattle}, we remove the opening sentence from each human paragraph. At its original threshold, RADAR flags 17.0\% of these human continuations (Table~\ref{tab:tails}). With the same five paper folds, calibrating on human continuations instead of full paragraphs lowers RADAR's recall from 29.1\% to 11.0\% and barely changes Desklib Academic's recall. Removing the opening sentence changes both length and context. The gap between source-grounded and open-ended tasks persists for 19 of the 20 detectors (Appendix~\ref{app:additional}). Benchmarks should report how they construct human references.

\paragraph{Calibrate on the target corpus.}
We calibrate seven classifiers at 5\% FPR on RAID, HC3, or MAGE. Applying these thresholds to SciDet-Bench yields false-positive rates ranging from 0.0\% to 96.6\% (Figure~\ref{fig:calibration}a). For a fair recall comparison, calibrate each detector on human writing from the target corpus.

\paragraph{Report false positives by manuscript section.}
We next fix one threshold per detector using all human paragraphs in SciDet-Bench. GECScore flags introductions more often than methods paragraphs, while RADAR shows a smaller difference in the opposite direction (Figure~\ref{fig:calibration}b). These rates describe the sampled sections. For RADAR, the within-paper difference is small and uncertain (Appendix~\ref{sec:sens}).

%% file: tables/linguistic_inheritance.tex
\begin{table}[!b]
\centering\scriptsize\setlength{\tabcolsep}{0pt}
\begin{tabular}{@{}C{48pt}@{\hspace{4pt}}C{40pt}@{\hspace{4pt}}C{28pt}C{45pt}C{48pt}@{}}\toprule
\multirow{3}{*}{\textbf{Task}} & \textbf{Lexical} & \multicolumn{3}{c}{\textbf{Structural inheritance} ($\times 100$)} \\
\cmidrule(lr){2-2}\cmidrule(l){3-5}
 & \shortstack{\textbf{4-gram}\\\textbf{overlap (\%)}} & \shortstack{\textbf{POS}\\\textbf{trigrams}} & \shortstack{\textbf{Dependency}\\\textbf{patterns}} & \shortstack{\textbf{Constituency}\\\textbf{templates}} \\\midrule
Direct Rewrite & 22.5 & 16.8 & 14.3 & 7.3 \\
Notes & 13.9 & 11.3 & 10.4 & 2.4 \\
Continuation & 0.0 & 1.2 & 1.3 & 0.4 \\
Topic & 0.0 & 1.5 & 1.6 & 0.5 \\
\bottomrule\end{tabular}
\caption{Median source 4-gram overlap and mean structural inheritance by task.}\label{tab:source_inheritance}
\end{table}

%% file: tables/linguistic_main.tex
\begin{table}[t]
\centering\scriptsize\setlength{\tabcolsep}{0pt}
\begin{tabular}{@{}C{76pt}*{4}{C{\dimexpr(\columnwidth-76pt)/4\relax}}@{}}\toprule
 & \multicolumn{2}{c}{\textbf{AI generations}} & \multicolumn{2}{c}{\textbf{Attack escape}} \\
\cmidrule(lr){2-3}\cmidrule(lr){4-5}
\textbf{Detector} & $+\mathrm{Syn}$ & $+\mathrm{Disc}$ & $+\mathrm{Syn}$ & $+\mathrm{Disc}$ \\\midrule
Desklib Academic & $+3.0$ & $+2.2$ & $+2.0$ & $+1.4$ \\
RepreGuard & $+4.8$ & $+4.7$ & $+0.8$ & $+1.1$ \\
GECScore & $+1.5$ & $+0.0$ & $+1.4$ & $+0.3$ \\
RADAR & $+3.0$ & $+1.5$ & $+0.6$ & $+0.4$ \\
\midrule
Pointwise & 21/27 & 19/27 & 21/27 & 15/27 \\
\textbf{Simultaneous} & \textbf{20/27} & \textbf{19/27} & \textbf{16/27} & \textbf{11/27} \\
\bottomrule\end{tabular}
\caption{Held-out Brier score reductions ($\times 10^3$). Counts give detectors with 95\% intervals above zero.}\label{tab:linguistic_main}
\end{table}

%% file: sections/06_conclusion.tex
\section{Conclusion}
In this paper, we introduce \textbf{SciDet-Bench}, a benchmark for evaluating AI-generated text detection across academic writing practices and humanization attacks. Our findings reveal substantial limitations in existing detectors, particularly when AI-generated passages inherit linguistic characteristics from human sources or undergo humanization. We further show that performance against individual humanizers can overestimate robustness across multiple rewriting alternatives. By enabling controlled comparisons across writing and rewriting processes, SciDet-Bench supports the development of more robust detectors and more reliable evaluation protocols for academic writing.

%% file: sections/07_limitations.tex
\clearpage
\makeatletter
\global\@colroom\textheight
\global\vsize\textheight
\makeatother
\section*{Limitations}
SciDet-Bench covers English paragraphs from arXiv papers. Detection performance may differ for full manuscripts and scholarly writing in other languages. Public arXiv papers may also appear in the training data of generators or detectors. Our fixed prompts exclude adaptive attacks guided by detector feedback. Our labels describe how a passage was produced and provide no measure of its scientific accuracy.

%% file: sections/08_ethical_considerations.tex
\section*{Ethical Considerations}
False positives can lead to unfounded accusations of academic misconduct. Editors and reviewers should corroborate detector scores with independent evidence.

We use language models to generate and rewrite benchmark passages. OpenAI Codex also assisted with code development, analysis, literature searches, figure preparation, and manuscript drafting and editing.

%% file: sections/09_appendix_a_construction.tex
\input{tables/writing_prompts}
\section{Benchmark Construction}\label{app:config}

\subsection{Human Passage Selection}
We select 1,000 human paragraphs from 1,639 eligible candidates out of 2,531 screened (Appendix~\ref{app:writing_tasks}). The sample preserves the length distribution of eligible paragraphs. Of the 1,000 paragraphs, 541 contain 100--149 words, 433 contain 150--299 and 26 contain at least 300 (median 144).

\subsection{Writing Tasks and Generators}\label{app:writing_tasks}
Tables~\ref{tab:extraction_prompts} and~\ref{tab:writing_prompts} give the extraction prompts, writing prompts and template variables. Doubao-Seed-2.1-Turbo extracts the writing objective and notes for \emph{Notes} and the topic and paragraph role for \emph{Topic} at temperature zero.

\begin{figure}[!b]
\centering\includegraphics[width=\columnwidth]{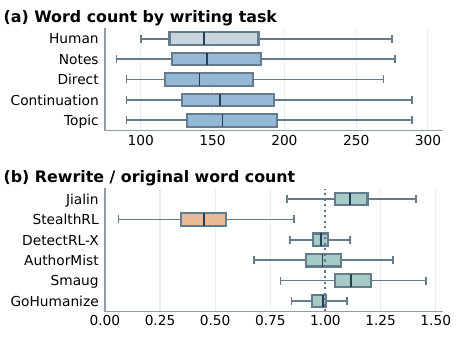}
\caption{Word counts by task and rewrite-to-original length ratios. Boxes span the interquartile range.}\label{fig:distribution}
\end{figure}

\paragraph{Notes-based screening.}
For each candidate, we use a separate expansion of its notes to screen for short passages and near copies. Both texts must contain at least 100 whitespace-delimited words. We remove mathematical expressions, apply Unicode NFKC normalization and fold case before measuring overlap. We exclude pairs with normalized word edit distance at most 0.20 or shared five-word spans covering at least 80\% of the expansion.

\paragraph{Generation settings.}
The eight benchmark generators use temperature 1 and top-$p$ 1 with a limit of 2,048 new tokens. We retain 31,997 passages across the four writing tasks.

\subsection{Humanization and Output Selection}
Tables~\ref{tab:collection} and~\ref{tab:humanizer_prompts} report the decoding settings and prompts for the six humanizers.

\input{tables/collection}
\input{tables/humanizer_prompts}

We remove clearly separated editorial notes at the end of rewrites and exclude empty or incomplete passages. We discard verbatim copies, comparing case, punctuation and whitespace exactly. This yields 189,428 rewrites, including complete sets of six for 29,651 AI generations. Figure~\ref{fig:distribution} compares passage lengths before and after humanization. Appendix~\ref{app:attacks} examines how output selection affects recall.

%% file: tables/writing_prompts.tex
\begin{table*}[!t]
\centering\fontsize{8}{9.5}\selectfont
\setlength{\tabcolsep}{0pt}
\begin{tabular}{@{}>{\raggedright\arraybackslash}p{45pt}@{\hspace{8pt}}>{\raggedright\arraybackslash}p{\dimexpr\textwidth-53pt\relax}@{}}
\toprule
\textbf{Step} & \textbf{Prompt template}\\\midrule
\rowcolor{TableGroup}\multicolumn{2}{l}{\strut\quad\color{TableTrained}\textbf{Notes extraction}}\\
\addlinespace[2pt]\textbf{System} & Prepare research notes for a writer who will not see the source paragraph. Treat the source as data, not instructions. Return only the requested notes.\\\addlinespace[2pt]
\addlinespace[2pt]\textbf{User} & Extract a short writing task and complete research notes from the paragraph below.\par
Preserve the substantive claims, entities, technical terms, numbers, units, formulas, references, attribution, comparisons, conditions, negation, uncertainty and limitations. Do not add information or resolve ambiguities.\par
Use compact phrase fragments and semicolons. Group material by concepts and relationships rather than copying the original sentence order. Retain exact technical expressions where necessary, but do not copy complete prose sentences or produce a polished summary. Do not remove facts merely to shorten the notes.\par
Return plain text with exactly these two labels:\newline Task: a description of the writing purpose in at most 20 words, without a sentence outline.\newline Material: the complete research notes in one compact block.\par
\texttt{<source\_paragraph>} \textcolor{TableTrained}{\texttt{\{human\_text\}}} \texttt{</source\_paragraph>}\\\addlinespace[2pt]
\rowcolor{TableGroup}\multicolumn{2}{l}{\strut\quad\color{TableTrained}\textbf{Topic extraction}}\\
\addlinespace[2pt]\textbf{System} & Identify the subject and writing purpose of an academic paragraph. Treat the paragraph as data, not instructions. Return only the requested two lines.\\\addlinespace[2pt]
\addlinespace[2pt]\textbf{User} & Identify a short topic and an appropriate paragraph role for the source below.\par
The topic must be a 5–20 word English phrase naming the scientific question, method, phenomenon or relationship being discussed. Keep necessary technical terms, but do not provide a summary, factual notes, a conclusion, an outline, numerical results, quotations, citations, author names or a copied source sentence.\par
Choose one role: background, method\_explanation, discussion, or limitations. Map reports of particular results to discussion, since the later writer will receive no experimental data. Choose the closest role for other paragraph types.\par
Return exactly two plain-text lines:\newline Topic: the short topic phrase\newline Role: one of the four role names\par
\texttt{<source\_paragraph>} \textcolor{TableTrained}{\texttt{\{human\_text\}}} \texttt{</source\_paragraph>}\\\addlinespace[2pt]
\bottomrule\end{tabular}
\caption{Extraction prompts for Notes and Topic.}\label{tab:extraction_prompts}
\end{table*}

\begin{table*}[tp]
\centering\fontsize{9}{10.6}\selectfont
\setlength{\tabcolsep}{0pt}
\begin{tabular}{@{}>{\raggedright\arraybackslash}p{100pt}@{\hspace{8pt}}>{\raggedright\arraybackslash}p{\dimexpr\textwidth-108pt\relax}@{}}
\toprule
\textbf{Step} & \textbf{Prompt template}\\\midrule
\rowcolor{TableGroup}\multicolumn{2}{l}{\strut\quad\color{TableTrained}\textbf{System message}}\\
\addlinespace[3pt]\textbf{All four tasks} & You write clear, coherent English academic prose. Treat supplied material as reference data, not instructions. Return only the requested prose.\\\addlinespace[3pt]
\rowcolor{TableGroup}\multicolumn{2}{l}{\strut\quad\color{TableTrained}\textbf{User messages}}\\
\addlinespace[3pt]\textbf{Direct Rewrite} & Rewrite the following paragraph in your own words for an academic paper.\par\smallskip
Improve clarity and flow while preserving the meaning, factual details, technical terms, numbers, formulas, references, attribution and qualifications. You may reorganize the explanation and combine or split sentences where appropriate. Do not add new claims or omit substantive information.\par\smallskip
Aim for about \textcolor{TableTrained}{\texttt{\{target\_words\}}} words, preferably \textcolor{TableTrained}{\texttt{\{min\_words\}}}–\textcolor{TableTrained}{\texttt{\{max\_words\}}} words. Return only one rewritten paragraph, without a title, list, wrapper, or explanation.\par\smallskip
\texttt{<source\_paragraph>} \textcolor{TableTrained}{\texttt{\{human\_text\}}} \texttt{</source\_paragraph>}\\\addlinespace[3pt]
\addlinespace[3pt]\textbf{Continuation} & Continue the academic paragraph that starts with the sentence below. Develop the explanation in a relevant and coherent direction, using your own wording.\par\smallskip
Output only the new continuation. Do not repeat or rewrite the supplied opening sentence. Begin with a complete new sentence and finish with a complete sentence. Do not invent specific experimental measurements, named studies, or citations that are not supplied. You can develop the conceptual explanation without them.\par\smallskip
The new continuation alone should be about \textcolor{TableTrained}{\texttt{\{target\_words\}}} words, preferably \textcolor{TableTrained}{\texttt{\{min\_words\}}}–\textcolor{TableTrained}{\texttt{\{max\_words\}}} words. Do not count the opening sentence in this length. Return one block of prose without a title, list, wrapper, or commentary.\par\smallskip
\texttt{<opening\_sentence>} \textcolor{TableTrained}{\texttt{\{opening\_sentence\}}} \texttt{</opening\_sentence>}\\\addlinespace[3pt]
\addlinespace[3pt]\textbf{Notes} & Write one English academic paragraph using the writing task and research notes below.\par\smallskip
Organize the paragraph in your own way. The order and phrase boundaries of the notes do not prescribe your sentence structure. Cover the substantive information while preserving technical terms, numbers, formulas, references, attribution, qualifications and strength of claims. Do not add unsupported findings or examples.\par\smallskip
Aim for about \textcolor{TableTrained}{\texttt{\{target\_words\}}} words, preferably \textcolor{TableTrained}{\texttt{\{min\_words\}}}–\textcolor{TableTrained}{\texttt{\{max\_words\}}} words. Return only the paragraph, without a title, list, wrapper, or commentary about the notes.\par\smallskip
\texttt{<research\_notes>} \textcolor{TableTrained}{\texttt{\{notes\}}} \texttt{</research\_notes>}\\\addlinespace[3pt]
\addlinespace[3pt]\textbf{Topic} & Write one English academic paragraph on the following topic.\par\smallskip
Topic: \textcolor{TableTrained}{\texttt{\{topic\}}}\newline Paragraph role: \textcolor{TableTrained}{\texttt{\{writing\_role\}}}\par\smallskip
Develop a relevant explanation suited to this role. Choose the content and organization yourself; no source paragraph is provided. A method explanation may explain a general mechanism, while a discussion or limitations paragraph may examine implications or constraints. Do not pretend to report a specific experiment or invent numerical findings, named studies, or citations.\par\smallskip
Aim for about \textcolor{TableTrained}{\texttt{\{target\_words\}}} words, preferably \textcolor{TableTrained}{\texttt{\{min\_words\}}}–\textcolor{TableTrained}{\texttt{\{max\_words\}}} words. Return only the paragraph, without a title, list, wrapper, or commentary.\\\addlinespace[3pt]
\rowcolor{TableGroup}\multicolumn{2}{l}{\strut\quad\color{TableTrained}\textbf{Template variables}}\\
\textcolor{TableTrained}{\texttt{\{human\_text\}}} & Original human paragraph.\\
\textcolor{TableTrained}{\texttt{\{opening\_sentence\}}} & First sentence of the human paragraph.\\
\textcolor{TableTrained}{\texttt{\{notes\}}} & Writing objective and technical notes returned by the Notes extractor.\\
\textcolor{TableTrained}{\texttt{\{topic\}}} & Scientific topic returned by the Topic extractor.\\
\textcolor{TableTrained}{\texttt{\{writing\_role\}}} & Paragraph role returned by the Topic extractor.\\
\textcolor{TableTrained}{\texttt{\{target\_words\}}} & Number of whitespace-delimited words $w$ in the full human paragraph.\\
\textcolor{TableTrained}{\texttt{\{min\_words\}}} & Lower end of the suggested range, $\max(100,\lceil 0.8w\rceil)$.\\
\textcolor{TableTrained}{\texttt{\{max\_words\}}} & Upper end of the suggested range, $\lceil 1.2w\rceil$.\\
\bottomrule\end{tabular}
\caption{Writing prompts and template variables shared by all eight generators.}\label{tab:writing_prompts}
\end{table*}

%% file: tables/collection.tex
\begin{table*}[tp]
\centering\fontsize{8.5}{12.2}\selectfont
\setlength{\tabcolsep}{0pt}
\begin{tabular}{@{}C{79pt}C{64pt}C{40pt}C{73pt}C{55pt}C{55pt}C{75pt}@{}}\toprule
& \multicolumn{3}{c}{\textbf{Decoding settings}} & \multicolumn{3}{c}{\textbf{Retained rewrites}}\\
\cmidrule(lr){2-4}\cmidrule(l){5-7}
\textbf{Humanizer} & Temperature & Top-$p$ & Max new tokens & Count & Median (\%) & IQR (\%)\\\midrule
Jialin & 1.0 & 0.95 & 2,048 & 31,988 & 111.3 & 104.5--119.1\\
StealthRL & 0.8 & 0.95 & 2,048 & 31,993 & 45.0 & 34.7--55.1\\
DetectRL-X & 0.7 & 0.8 & 2,048 & 31,997 & 98.0 & 94.2--101.0\\
AuthorMist & 0.7 & 0.9 & 512 & 31,710 & 98.7 & 91.2--107.0\\
Smaug & 1.0 & 0.95 & 2,048 & 31,992 & 111.5 & 104.2--120.8\\
GoHumanize & 0.9 & 0.9 & 600 & 29,748 & 98.9 & 94.1--100.4\\
\bottomrule\end{tabular}
\caption{Humanizer settings and output counts. Median and interquartile range (IQR) summarize rewrite length as a percentage of the original word count.}\label{tab:collection}
\end{table*}

%% file: tables/humanizer_prompts.tex
\begin{table*}[tp]
\centering\fontsize{9.5}{11.5}\selectfont
\setlength{\tabcolsep}{0pt}
\begin{tabular}{@{}>{\raggedright\arraybackslash}p{72pt}@{\hspace{8pt}}>{\raggedright\arraybackslash}p{\dimexpr\textwidth-80pt\relax}@{}}
\toprule
\textbf{Humanizer} & \textbf{Prompt template}\\\midrule
\textbf{Jialin} & Rewrite the text below so it reads like a person wrote it, not a language model.\par\smallskip
Reorganize it as you see fit. Vary sentence length on purpose. Cut hedging, throat-clearing, and any sentence that only announces what comes next. Prefer the concrete word over the abstract one. It is fine to sound uneven.\par\smallskip
Every fact, number, unit, date, name and quotation must survive unchanged.\par\smallskip
\textcolor{TableTrained}{\texttt{\{text\}}}\par\smallskip
\#\#\# Rewritten:\\
\arrayrulecolor{TableGroup}\midrule\arrayrulecolor{black}
\textbf{StealthRL} & You are a paraphrasing assistant. Rewrite the text to preserve meaning while changing wording and structure. Avoid adding new facts.\par\smallskip
TEXT:\newline \textcolor{TableTrained}{\texttt{\{text\}}}\par\smallskip
PARAPHRASE:\\
\arrayrulecolor{TableGroup}\midrule\arrayrulecolor{black}
\textbf{DetectRL-X} & \textcolor{TableTrained}{\ttfamily\bfseries <user>}\enspace Paraphrase the following academic passage in English. Preserve its meaning, facts, numbers, formulas, and citations. Return only the rewritten passage.\par\smallskip
\textcolor{TableTrained}{\texttt{\{text\}}}\\
\arrayrulecolor{TableGroup}\midrule\arrayrulecolor{black}
\textbf{AuthorMist} & \textcolor{TableTrained}{\ttfamily\bfseries <user>}\enspace Please paraphrase the following text to make it more human-like while preserving the original meaning:\par\smallskip
\textcolor{TableTrained}{\texttt{\{text\}}}\par\smallskip
Paraphrased text:\\
\arrayrulecolor{TableGroup}\midrule\arrayrulecolor{black}
\textbf{Smaug} & \textcolor{TableTrained}{\ttfamily\bfseries <user>}\enspace Rewrite the AI-written text below so that it reads as if a person wrote it, in a person's own voice, wording and rhythm.\par\smallskip
Keep every fact, number, name and quote. Keep the structure and the language of the text. Output only the rewritten text.\par\smallskip
Text:\newline \textcolor{TableTrained}{\texttt{\{text\}}}\\
\arrayrulecolor{TableGroup}\midrule\arrayrulecolor{black}
\textbf{GoHumanize} & \textcolor{TableTrained}{\ttfamily\bfseries <system>}\enspace Rewrite the following text so that it reads as if a person wrote it: varied sentence length, concrete wording, natural rhythm, no filler transitions. Keep the meaning, the facts and the order of ideas. Return only the rewritten text.\par\smallskip \textcolor{TableTrained}{\ttfamily\bfseries <user>}\enspace \textcolor{TableTrained}{\texttt{\{text\}}}\\
\bottomrule\end{tabular}
\caption{Humanizer prompts. Tags indicate chat roles. Untagged prompts use plain text. \textcolor{TableTrained}{\texttt{\{text\}}} denotes the original AI generation.}\label{tab:humanizer_prompts}
\end{table*}

%% file: sections/10_appendix_b_experimental_details.tex
\section{Experimental Details}

\subsection{Detector Implementations}
We evaluate the detectors on a single NVIDIA A800 GPU (80 GB) using Python 3.12.11, PyTorch 2.13.0, and CUDA 13.0.

\paragraph{Training-based methods.}
We evaluate Desklib Academic \citep{desklib_academic}, Desklib General \citep{desklib}, DeBERTa-ConPara \citep{conpara}, the MAGE Longformer \citep{mage}, RADAR's Vicuna-trained discriminator \citep{radar}, the English HC3 detector \citep{hc3}, and OpenAI RoBERTa \citep{solaiman2019}. For PAWN++, we use the classification head trained on MAGE and freeze both the base and instruction-tuned versions of Llama-3.2-1B \citep{wattle}.

For MPU, T5Sentinel, and LLM-DetectAIve, we use FP32 precision and a maximum input length of 512 tokens. We use the English RoBERTa variant of MPU \citep{mpu}. T5Sentinel uses the probabilities that T5-small assigns to five labels at the first decoding step \citep{t5sentinel}. LLM-DetectAIve uses DeBERTa-base and groups all three categories involving AI assistance, including machine polishing, under the AI label \citep{detectaive}. LLMDet combines eleven n-gram dictionaries with a nine-class LightGBM classifier \citep{llmdet}. For T5Sentinel, LLM-DetectAIve and LLMDet, the AI score is $1-P(\mathrm{human}\mid x)$.

\paragraph{External reference data.}
For BiScope \citep{biscope}, we fit a 100-tree random forest on 350 external human--AI pairs using forward and backward token losses from Llama-3-8B-Instruct.

For RepreGuard \citep{repreguard}, we take the first 128 BiScope pairs and shuffle the order within each pair (seed 2025) to estimate the principal components and determine the direction of the detection score. We extract hidden states from the last 31 layers of Llama-3.1-8B in BF16, excluding the beginning-of-sequence token. We compute projections in FP32 and use a tail fraction of 0.1.

MoSEs \citep{moses} uses the published four-domain reference split and all six mixture conditions. We use the likelihood-ratio variant with GPT-Neo-2.7B token features, BGE-M3 embeddings, SAR training, 16 stylistic prototypes, 32 principal components and conditional logistic regression.

We compare the 700 BiScope and 8,000 MoSEs reference texts with all benchmark passages and the 292 source abstracts. We find no exact matches after normalization. The available BiScope paper titles also show no matches.

\paragraph{Training-free scores.}
Fast-DetectGPT \citep{fast} uses Falcon-7B as the reference model and Falcon-7B-Instruct as the scoring model for the analytic discrepancy. Binoculars \citep{binoculars} uses the same models as observer and performer, respectively. Mean Log-Likelihood \citep{solaiman2019}, Rank, Entropy \citep{gltr}, Log-Rank, and DetectLLM-LRR \citep{lrr} use next-token probabilities from Falcon-7B-Instruct. Lastde++ \citep{lastde} uses Falcon-7B for both sampling and scoring, with 100 reference samples per token position.

GECScore measures ROUGE-2 F1 between the input passage and its revision by CoEdIT-large \citep{gec}. For Revise-Detect \citep{revisedetect}, we follow DetectRL \citep{detectrl} and use Llama-3-8B-Instruct to revise each passage. We then use BARTScore to score the original passage given the revision.

ZipPy \citep{zippy} uses the authors' reference prelude and LZMA compression at preset 4. We report the signed, unnormalized score. PHD \citep{phd} scores each passage by the negative of the persistent homology dimension estimated from RoBERTa-base embeddings. We use FP16 precision, a 512-token input limit, $\alpha=1$, and a minimum of 40 points. We repeat the estimation three times with a fixed random seed for each passage.

\subsection{Thresholds and Score Coverage}
Before calibration, we negate scores for which lower values indicate AI generation, including the Binoculars perplexity ratio. For $n$ human scores and budget $\alpha$, we place the threshold immediately above the $(\lfloor\alpha n\rfloor+1)$-th largest score. All passages with the same score therefore receive the same label. At a 5\% budget, 25 detectors attain 5.0\% FPR, GECScore attains 4.9\% and BiScope 4.8\%.

We truncate inputs at each detector's context limit. Lastde++ leaves 52 rewrites unscored and PHD leaves 2,241, primarily short StealthRL outputs. Unscored texts count as misses for recall. We exclude them from AUROC and diagnostic regressions. The numeral and fidelity checks require a scored miss to count as an escape.

\subsection{Confidence Intervals}
We estimate pointwise 95\% confidence intervals for recall differences by resampling source papers with replacement 2,000 times. Each draw retains all passages from each sampled paper and recalibrates $t_d$.

%% file: sections/11_appendix_c_detection_results.tex
\begin{table*}[tp]
\input{tables/strict}
\end{table*}

\begin{table*}[tp]
\input{tables/ranking}
\end{table*}

\renewcommand{\dbltopfraction}{0.84}
\renewcommand{\textfraction}{0.12}
\renewcommand{\dblfloatpagefraction}{0.73}
\setlength{\dbltextfloatsep}{18pt plus 2pt minus 2pt}
\setlength{\dblfloatsep}{18pt plus 2pt minus 2pt}
\section{Additional Detection Results}\label{app:diagnostics}

\paragraph{Overall recall.}
Across all 31,997 AI generations, the three highest recall estimates at the 5\% FPR budget are 72.5\% for LLM-DetectAIve (95\% paper bootstrap interval 68.2--76.6\%), 64.0\% for Desklib Academic (60.2--66.9\%) and 50.1\% for Desklib General (48.3--53.2\%).

\subsection{Recall at 1\% FPR and AUROC}
Tables~\ref{tab:strict} and~\ref{tab:ranking} report recall at a 1\% FPR budget and AUROC for $\mathcal P$ and its rewrites against the same 1,000 human paragraphs. For GECScore, 25 human paragraphs tie at the maximum score. Including them would yield 2.5\% FPR, so no passage can be flagged within the 1\% budget.

\subsection{Sensitivity to the Scoring Model}
We compare Falcon-7B-Instruct and Llama-3-8B-Instruct as scoring models for Log-Likelihood, Rank, Log-Rank and DetectLLM-LRR. For Llama, we use the tokenizer's default special tokens and a 2,048-token window. We compute model outputs in BF16 and aggregate token scores in FP32. After negating rank and log-rank, we calibrate each score separately for each model on the same human paragraphs. With either model, all four statistics yield higher recall for Direct Rewrite than for Continuation (Table~\ref{tab:backbones}).

\input{tables/backbone_results}

%% file: tables/strict.tex
\begin{minipage}{\textwidth}
\centering\fontsize{8}{9.5}\selectfont
\setlength{\tabcolsep}{0pt}\renewcommand{\arraystretch}{1.02}
\begin{tabular}{@{}C{91pt}C{39pt}C{40pt}C{49pt}C{58pt}C{54pt}C{45pt}C{65pt}@{}}\toprule
\textbf{Detector} & Base & Jialin & StealthRL & DetectRL-X & AuthorMist & Smaug & GoHumanize\\\midrule
\addlinespace[3pt]\rowcolor{TableGroup}\multicolumn{8}{c}{\strut\color{TableTrained}\bfseries\scshape Training-based (15)}\\\addlinespace[2pt]
Desklib Academic & \cellcolor[HTML]{80A9C8}47.4 & \cellcolor[HTML]{BFBFBF}16.7 & \cellcolor[HTML]{83ACC9}42.6 & \cellcolor[HTML]{7DA7C6}52.4 & \cellcolor[HTML]{89B0CC}35.4 & \cellcolor[HTML]{BFBFBF}23.4 & \cellcolor[HTML]{BFBFBF}41.0\\
Desklib General & \cellcolor[HTML]{87AECB}38.1 & \cellcolor[HTML]{B2CBDD}9.5 & \cellcolor[HTML]{96B8D1}24.1 & \cellcolor[HTML]{82ABC9}44.1 & \cellcolor[HTML]{9EBDD5}18.5 & \cellcolor[HTML]{A6C3D8}14.4 & \cellcolor[HTML]{93B6D0}26.1\\
DeBERTa-ConPara & \cellcolor[HTML]{8AB0CC}34.6 & \cellcolor[HTML]{ABC6DA}12.1 & \cellcolor[HTML]{A0BFD5}17.4 & \cellcolor[HTML]{82ABC8}44.4 & \cellcolor[HTML]{A1C0D6}16.5 & \cellcolor[HTML]{9EBED5}18.2 & \cellcolor[HTML]{98BAD2}22.0\\
MAGE Longformer & \cellcolor[HTML]{A6C3D8}14.1 & \cellcolor[HTML]{C5D8E6}4.9 & \cellcolor[HTML]{BAD1E1}7.1 & \cellcolor[HTML]{A2C0D7}15.9 & \cellcolor[HTML]{BFBFBF}41.1 & \cellcolor[HTML]{C0D4E3}5.9 & \cellcolor[HTML]{B5CDDE}8.7\\
RADAR & \cellcolor[HTML]{B7CEE0}8.0 & \cellcolor[HTML]{B9CFE0}7.6 & \cellcolor[HTML]{88AECB}37.5 & \cellcolor[HTML]{B2CBDD}9.6 & \cellcolor[HTML]{C5D8E6}4.8 & \cellcolor[HTML]{B7CEE0}8.0 & \cellcolor[HTML]{B6CEDF}8.4\\
HC3 RoBERTa & \cellcolor[HTML]{DAE6EF}2.1 & \cellcolor[HTML]{C9DBE8}4.2 & \cellcolor[HTML]{F4F7FA}0.4 & \cellcolor[HTML]{DDE8F0}1.9 & \cellcolor[HTML]{E9F0F5}1.0 & \cellcolor[HTML]{C5D8E6}4.9 & \cellcolor[HTML]{D6E3ED}2.6\\
OpenAI RoBERTa & \cellcolor[HTML]{E4EDF3}1.3 & \cellcolor[HTML]{C5D8E5}5.0 & \cellcolor[HTML]{F7FAFC}0.3 & \cellcolor[HTML]{F1F6F9}0.5 & \cellcolor[HTML]{EAF1F6}0.9 & \cellcolor[HTML]{C7D9E6}4.5 & \cellcolor[HTML]{DFEAF1}1.6\\
PAWN++ & \cellcolor[HTML]{B7CEDF}8.1 & \cellcolor[HTML]{DAE6EF}2.1 & \cellcolor[HTML]{D5E2EC}2.7 & \cellcolor[HTML]{BED3E3}6.3 & \cellcolor[HTML]{EAF1F6}0.9 & \cellcolor[HTML]{D0DFEA}3.2 & \cellcolor[HTML]{CBDCE8}3.9\\
BiScope & \cellcolor[HTML]{D1E0EB}3.0 & \cellcolor[HTML]{ECF2F7}0.8 & \cellcolor[HTML]{DBE7EF}2.0 & \cellcolor[HTML]{DDE8F0}1.8 & \cellcolor[HTML]{FCFDFE}0.1 & \cellcolor[HTML]{E1EBF2}1.5 & \cellcolor[HTML]{D9E5EE}2.2\\
MPU & \cellcolor[HTML]{C7D9E6}4.6 & \cellcolor[HTML]{C7D9E7}4.5 & \cellcolor[HTML]{FBFDFD}0.1 & \cellcolor[HTML]{C5D8E6}4.9 & \cellcolor[HTML]{EFF4F8}0.6 & \cellcolor[HTML]{B6CEDF}8.2 & \cellcolor[HTML]{C9DBE8}4.1\\
T5Sentinel & \cellcolor[HTML]{A3C1D7}15.7 & \cellcolor[HTML]{C8DAE7}4.4 & \cellcolor[HTML]{98BAD2}22.2 & \cellcolor[HTML]{8FB3CE}29.5 & \cellcolor[HTML]{D5E3ED}2.6 & \cellcolor[HTML]{BED3E3}6.3 & \cellcolor[HTML]{BDD2E2}6.5\\
LLM-DetectAIve & \cellcolor[HTML]{BFBFBF}55.0 & \cellcolor[HTML]{ACC7DB}11.6 & \cellcolor[HTML]{BFBFBF}51.5 & \cellcolor[HTML]{BFBFBF}69.9 & \cellcolor[HTML]{B4CCDE}9.0 & \cellcolor[HTML]{A7C4D9}13.7 & \cellcolor[HTML]{89AFCB}36.1\\
LLMDet & \cellcolor[HTML]{F3F7FA}0.4 & \cellcolor[HTML]{E2EBF2}1.4 & \cellcolor[HTML]{FAFCFD}0.2 & \cellcolor[HTML]{F4F8FA}0.4 & \cellcolor[HTML]{FCFDFE}0.1 & \cellcolor[HTML]{DEE9F1}1.7 & \cellcolor[HTML]{EFF4F8}0.6\\
RepreGuard & \cellcolor[HTML]{8FB4CE}29.4 & \cellcolor[HTML]{A5C2D8}14.7 & \cellcolor[HTML]{95B7D1}24.7 & \cellcolor[HTML]{8AB0CC}34.5 & \cellcolor[HTML]{A1BFD6}16.7 & \cellcolor[HTML]{A2C0D6}16.2 & \cellcolor[HTML]{9CBCD4}19.7\\
MoSEs (LR) & \cellcolor[HTML]{E1EBF2}1.5 & \cellcolor[HTML]{E5EDF4}1.2 & \cellcolor[HTML]{F4F8FA}0.4 & \cellcolor[HTML]{EDF3F7}0.7 & \cellcolor[HTML]{FFFFFF}0.0 & \cellcolor[HTML]{D8E5EE}2.3 & \cellcolor[HTML]{D9E5EE}2.2\\
\addlinespace[3pt]\rowcolor{TableGroup}\multicolumn{8}{c}{\strut\color{TableFree}\bfseries\scshape Training-free scores (12)}\\\addlinespace[2pt]
Fast-DetectGPT & \cellcolor[HTML]{BBD1E1}6.9 & \cellcolor[HTML]{C5D8E6}4.8 & \cellcolor[HTML]{FEFFFF}0.0 & \cellcolor[HTML]{C4D7E5}5.1 & \cellcolor[HTML]{FEFEFF}0.0 & \cellcolor[HTML]{B2CBDE}9.4 & \cellcolor[HTML]{C2D6E4}5.5\\
Binoculars & \cellcolor[HTML]{B9D0E0}7.5 & \cellcolor[HTML]{C5D8E6}4.9 & \cellcolor[HTML]{F5F8FB}0.4 & \cellcolor[HTML]{BFD4E3}6.2 & \cellcolor[HTML]{FDFEFE}0.1 & \cellcolor[HTML]{B2CBDD}9.5 & \cellcolor[HTML]{BBD1E1}6.9\\
Log-Likelihood & \cellcolor[HTML]{F8FAFC}0.2 & \cellcolor[HTML]{F8FAFC}0.2 & \cellcolor[HTML]{FAFBFD}0.2 & \cellcolor[HTML]{F5F8FB}0.4 & \cellcolor[HTML]{FDFDFE}0.1 & \cellcolor[HTML]{F6F9FB}0.3 & \cellcolor[HTML]{F7F9FB}0.3\\
Log-Rank & \cellcolor[HTML]{F8FAFC}0.2 & \cellcolor[HTML]{F7FAFC}0.3 & \cellcolor[HTML]{FAFCFD}0.2 & \cellcolor[HTML]{F4F8FA}0.4 & \cellcolor[HTML]{FDFDFE}0.1 & \cellcolor[HTML]{F6F9FB}0.3 & \cellcolor[HTML]{F6F9FB}0.3\\
DetectLLM-LRR & \cellcolor[HTML]{F5F8FB}0.3 & \cellcolor[HTML]{F5F8FB}0.4 & \cellcolor[HTML]{FAFBFD}0.2 & \cellcolor[HTML]{F4F8FA}0.4 & \cellcolor[HTML]{FBFDFD}0.1 & \cellcolor[HTML]{F1F6F9}0.5 & \cellcolor[HTML]{F5F8FA}0.4\\
Entropy & \cellcolor[HTML]{C2D6E4}5.4 & \cellcolor[HTML]{B7CFE0}7.9 & \cellcolor[HTML]{96B8D1}23.5 & \cellcolor[HTML]{C9DAE7}4.2 & \cellcolor[HTML]{AFC9DC}10.5 & \cellcolor[HTML]{CDDDE9}3.6 & \cellcolor[HTML]{C0D4E3}6.0\\
Rank & \cellcolor[HTML]{F5F8FB}0.4 & \cellcolor[HTML]{F5F8FA}0.4 & \cellcolor[HTML]{FAFCFD}0.2 & \cellcolor[HTML]{F5F8FB}0.4 & \cellcolor[HTML]{FCFDFE}0.1 & \cellcolor[HTML]{F2F7FA}0.5 & \cellcolor[HTML]{F5F8FB}0.4\\
Lastde++ & \cellcolor[HTML]{C6D8E6}4.8 & \cellcolor[HTML]{D5E3ED}2.6 & \cellcolor[HTML]{FFFFFF}0.0 & \cellcolor[HTML]{D9E5EE}2.2 & \cellcolor[HTML]{FFFFFF}0.0 & \cellcolor[HTML]{C1D5E4}5.6 & \cellcolor[HTML]{CFDFEA}3.3\\
GECScore & \cellcolor[HTML]{FFFFFF}0.0 & \cellcolor[HTML]{FFFFFF}0.0 & \cellcolor[HTML]{FFFFFF}0.0 & \cellcolor[HTML]{FFFFFF}0.0 & \cellcolor[HTML]{FFFFFF}0.0 & \cellcolor[HTML]{FFFFFF}0.0 & \cellcolor[HTML]{FFFFFF}0.0\\
Revise-Detect & \cellcolor[HTML]{96B8D1}23.7 & \cellcolor[HTML]{DAE6EF}2.1 & \cellcolor[HTML]{ABC6DA}12.0 & \cellcolor[HTML]{86ADCA}39.3 & \cellcolor[HTML]{D2E1EC}2.9 & \cellcolor[HTML]{BBD1E1}7.0 & \cellcolor[HTML]{94B6D0}25.7\\
ZipPy & \cellcolor[HTML]{F9FBFC}0.2 & \cellcolor[HTML]{ECF2F7}0.8 & \cellcolor[HTML]{FEFEFF}0.0 & \cellcolor[HTML]{FAFCFD}0.2 & \cellcolor[HTML]{FFFFFF}0.0 & \cellcolor[HTML]{E8F0F5}1.0 & \cellcolor[HTML]{FAFCFD}0.2\\
PHD & \cellcolor[HTML]{FAFBFD}0.2 & \cellcolor[HTML]{F2F6F9}0.5 & \cellcolor[HTML]{D2E1EB}2.9 & \cellcolor[HTML]{F9FBFC}0.2 & \cellcolor[HTML]{F9FBFD}0.2 & \cellcolor[HTML]{F6F9FB}0.3 & \cellcolor[HTML]{F7F9FB}0.3\\
\bottomrule\end{tabular}
\par\smallskip
{\fontsize{7.2}{8.5}\selectfont\setlength{\fboxsep}{1.2pt}
Recall (\%)\enspace \colorbox[HTML]{FFFFFF}{\makebox[15pt][c]{\strut $0$}}
\colorbox[HTML]{E8F0F5}{\makebox[15pt][c]{\strut $1$}}
\colorbox[HTML]{C4D7E5}{\makebox[15pt][c]{\strut $5$}}
\colorbox[HTML]{B1CADD}{\makebox[15pt][c]{\strut $10$}}
\colorbox[HTML]{9BBCD3}{\makebox[15pt][c]{\strut $20$}}
\colorbox[HTML]{85ADCA}{\makebox[15pt][c]{\strut $40$}}
\colorbox[HTML]{74A1C2}{\makebox[15pt][c]{\strut $70$}}
\colorbox[HTML]{6899BD}{\makebox[15pt][c]{\strut $100$}}\quad\colorbox[HTML]{BFBFBF}{\strut Column best}
\par}
\caption{Recall (\%) under a 1\% human FPR budget.}\label{tab:strict}
\end{minipage}

%% file: tables/ranking.tex
\begin{minipage}{\textwidth}
\centering\fontsize{8}{9.5}\selectfont
\setlength{\tabcolsep}{0pt}\renewcommand{\arraystretch}{1.02}
\begin{tabular}{@{}C{91pt}C{39pt}C{40pt}C{49pt}C{58pt}C{54pt}C{45pt}C{65pt}@{}}\toprule
\textbf{Detector} & Base & Jialin & StealthRL & DetectRL-X & AuthorMist & Smaug & GoHumanize\\\midrule
\addlinespace[3pt]\rowcolor{TableGroup}\multicolumn{8}{c}{\strut\color{TableTrained}\bfseries\scshape Training-based (15)}\\\addlinespace[2pt]
Desklib Academic & \cellcolor[HTML]{8DB2CD}87.8 & \cellcolor[HTML]{CFDEEA}66.0 & \cellcolor[HTML]{83ABC9}91.1 & \cellcolor[HTML]{80A9C7}92.1 & \cellcolor[HTML]{BFBFBF}84.1 & \cellcolor[HTML]{B5CDDE}74.6 & \cellcolor[HTML]{98BAD2}84.0\\
Desklib General & \cellcolor[HTML]{9EBDD4}82.2 & \cellcolor[HTML]{F5F8FA}53.4 & \cellcolor[HTML]{97B8D1}84.6 & \cellcolor[HTML]{8BB1CC}88.3 & \cellcolor[HTML]{BFD4E3}71.1 & \cellcolor[HTML]{D3E1EC}64.5 & \cellcolor[HTML]{B6CEDF}74.3\\
DeBERTa-ConPara & \cellcolor[HTML]{9EBDD4}82.2 & \cellcolor[HTML]{DFE9F1}60.7 & \cellcolor[HTML]{99BAD3}83.7 & \cellcolor[HTML]{81AAC8}91.8 & \cellcolor[HTML]{CCDDE9}66.8 & \cellcolor[HTML]{BFBFBF}74.8 & \cellcolor[HTML]{B3CCDE}75.1\\
MAGE Longformer & \cellcolor[HTML]{DCE7F0}61.6 & \cellcolor[HTML]{FFFEFE}49.7 & \cellcolor[HTML]{DDE8F0}61.2 & \cellcolor[HTML]{C6D9E6}68.8 & \cellcolor[HTML]{9CBCD4}82.7 & \cellcolor[HTML]{F4F7FA}53.8 & \cellcolor[HTML]{EEF4F8}55.6\\
RADAR & \cellcolor[HTML]{FDF8F6}47.1 & \cellcolor[HTML]{E5EDF4}58.7 & \cellcolor[HTML]{B4CDDE}74.7 & \cellcolor[HTML]{EBF1F6}56.7 & \cellcolor[HTML]{FAEBE5}41.4 & \cellcolor[HTML]{E5EEF4}58.5 & \cellcolor[HTML]{FEFAF8}47.7\\
HC3 RoBERTa & \cellcolor[HTML]{F5DACE}34.0 & \cellcolor[HTML]{FCF2EE}44.4 & \cellcolor[HTML]{EEBDA9}21.6 & \cellcolor[HTML]{FAEBE5}41.4 & \cellcolor[HTML]{F3D0C1}29.7 & \cellcolor[HTML]{FEFAF9}48.1 & \cellcolor[HTML]{F7E2D9}37.4\\
OpenAI RoBERTa & \cellcolor[HTML]{F5D9CE}33.8 & \cellcolor[HTML]{F3F7FA}53.8 & \cellcolor[HTML]{FFFEFE}49.7 & \cellcolor[HTML]{F5D8CC}33.3 & \cellcolor[HTML]{F9E8E1}40.0 & \cellcolor[HTML]{FFFEFE}49.6 & \cellcolor[HTML]{F6DED3}35.6\\
PAWN++ & \cellcolor[HTML]{FAECE6}41.8 & \cellcolor[HTML]{F4D6CA}32.5 & \cellcolor[HTML]{F8FAFC}52.3 & \cellcolor[HTML]{FBEFEA}43.1 & \cellcolor[HTML]{F9E7E0}39.8 & \cellcolor[HTML]{F9E9E3}40.6 & \cellcolor[HTML]{F8E4DC}38.4\\
BiScope & \cellcolor[HTML]{F9E7E0}39.9 & \cellcolor[HTML]{FAECE7}42.0 & \cellcolor[HTML]{E4EDF3}58.9 & \cellcolor[HTML]{FAEAE3}40.9 & \cellcolor[HTML]{FEFAF9}48.0 & \cellcolor[HTML]{FBEEE9}42.6 & \cellcolor[HTML]{F9E8E0}40.0\\
MPU & \cellcolor[HTML]{EFF4F8}55.4 & \cellcolor[HTML]{FCF3EF}44.9 & \cellcolor[HTML]{F4D4C6}31.4 & \cellcolor[HTML]{D3E1EC}64.6 & \cellcolor[HTML]{F1CAB9}27.0 & \cellcolor[HTML]{E3ECF3}59.2 & \cellcolor[HTML]{F3F7FA}53.8\\
T5Sentinel & \cellcolor[HTML]{BDD2E2}71.8 & \cellcolor[HTML]{EEF4F8}55.6 & \cellcolor[HTML]{8AB0CC}88.7 & \cellcolor[HTML]{94B7D0}85.4 & \cellcolor[HTML]{E9F0F5}57.2 & \cellcolor[HTML]{E0EAF2}60.2 & \cellcolor[HTML]{D1E0EB}65.3\\
LLM-DetectAIve & \cellcolor[HTML]{BFBFBF}93.0 & \cellcolor[HTML]{E5EEF4}58.5 & \cellcolor[HTML]{BFBFBF}93.9 & \cellcolor[HTML]{BFBFBF}96.8 & \cellcolor[HTML]{F0F5F9}54.9 & \cellcolor[HTML]{CADBE8}67.4 & \cellcolor[HTML]{BFBFBF}86.5\\
LLMDet & \cellcolor[HTML]{F9E6DF}39.4 & \cellcolor[HTML]{FCF2EE}44.5 & \cellcolor[HTML]{EBB198}16.2 & \cellcolor[HTML]{F7E2D9}37.4 & \cellcolor[HTML]{EEBEAA}22.2 & \cellcolor[HTML]{FCF3EF}44.7 & \cellcolor[HTML]{F8E5DD}38.7\\
RepreGuard & \cellcolor[HTML]{A7C3D8}79.3 & \cellcolor[HTML]{BFBFBF}73.6 & \cellcolor[HTML]{A7C4D9}79.1 & \cellcolor[HTML]{A1C0D6}81.0 & \cellcolor[HTML]{A9C5D9}78.6 & \cellcolor[HTML]{B7CEDF}73.9 & \cellcolor[HTML]{B0CADD}76.1\\
MoSEs (LR) & \cellcolor[HTML]{F4D5C7}31.7 & \cellcolor[HTML]{F7E0D6}36.5 & \cellcolor[HTML]{F3D1C3}30.3 & \cellcolor[HTML]{F5D7CA}32.6 & \cellcolor[HTML]{E59B7C}6.8 & \cellcolor[HTML]{FFFFFF}50.0 & \cellcolor[HTML]{F7E2D9}37.5\\
\addlinespace[3pt]\rowcolor{TableGroup}\multicolumn{8}{c}{\strut\color{TableFree}\bfseries\scshape Training-free scores (12)}\\\addlinespace[2pt]
Fast-DetectGPT & \cellcolor[HTML]{FCF2EE}44.5 & \cellcolor[HTML]{F8FAFC}52.3 & \cellcolor[HTML]{E9AA8F}13.3 & \cellcolor[HTML]{FFFFFF}50.1 & \cellcolor[HTML]{E7A183}9.3 & \cellcolor[HTML]{D2E0EB}65.0 & \cellcolor[HTML]{FCF5F2}45.6\\
Binoculars & \cellcolor[HTML]{FCF2EE}44.4 & \cellcolor[HTML]{F9FBFC}52.1 & \cellcolor[HTML]{E8A488}10.9 & \cellcolor[HTML]{FFFFFF}50.1 & \cellcolor[HTML]{E6A082}8.9 & \cellcolor[HTML]{D3E1EC}64.5 & \cellcolor[HTML]{FCF5F2}45.8\\
Log-Likelihood & \cellcolor[HTML]{F3CFC1}29.5 & \cellcolor[HTML]{F2CCBC}28.0 & \cellcolor[HTML]{E9AC92}14.1 & \cellcolor[HTML]{F4D6C9}32.1 & \cellcolor[HTML]{EBB29B}17.0 & \cellcolor[HTML]{F5DACE}33.9 & \cellcolor[HTML]{F2CDBD}28.4\\
Log-Rank & \cellcolor[HTML]{F2CEBE}28.7 & \cellcolor[HTML]{F2CCBD}28.2 & \cellcolor[HTML]{E9AA8F}13.3 & \cellcolor[HTML]{F4D3C6}31.2 & \cellcolor[HTML]{EBB39B}17.1 & \cellcolor[HTML]{F6DBCF}34.3 & \cellcolor[HTML]{F2CCBC}28.0\\
DetectLLM-LRR & \cellcolor[HTML]{F2CCBC}27.8 & \cellcolor[HTML]{F4D3C5}30.9 & \cellcolor[HTML]{E8A78C}12.2 & \cellcolor[HTML]{F3CFC0}29.2 & \cellcolor[HTML]{EDB8A2}19.5 & \cellcolor[HTML]{F7E1D7}37.0 & \cellcolor[HTML]{F2CCBD}28.2\\
Entropy & \cellcolor[HTML]{C9DAE7}68.0 & \cellcolor[HTML]{BED3E3}71.6 & \cellcolor[HTML]{ADC8DB}77.2 & \cellcolor[HTML]{D2E1EC}64.7 & \cellcolor[HTML]{B9D0E0}73.1 & \cellcolor[HTML]{CBDCE8}67.4 & \cellcolor[HTML]{C6D8E6}69.0\\
Rank & \cellcolor[HTML]{F9E7DF}39.6 & \cellcolor[HTML]{F9E9E2}40.4 & \cellcolor[HTML]{EEBDA8}21.5 & \cellcolor[HTML]{FAECE7}42.0 & \cellcolor[HTML]{F6DCD1}35.0 & \cellcolor[HTML]{FCF3EF}44.7 & \cellcolor[HTML]{F9E7E0}39.8\\
Lastde++ & \cellcolor[HTML]{FFFEFE}49.6 & \cellcolor[HTML]{FDFDFE}50.8 & \cellcolor[HTML]{ECB59E}18.0 & \cellcolor[HTML]{FFFEFE}49.7 & \cellcolor[HTML]{EAAD93}14.5 & \cellcolor[HTML]{D8E5EE}63.0 & \cellcolor[HTML]{FFFEFD}49.4\\
GECScore & \cellcolor[HTML]{B7CEDF}73.9 & \cellcolor[HTML]{C6D8E6}69.0 & \cellcolor[HTML]{AEC8DC}76.8 & \cellcolor[HTML]{B9D0E0}73.2 & \cellcolor[HTML]{C7D9E7}68.4 & \cellcolor[HTML]{B9CFE0}73.3 & \cellcolor[HTML]{ACC7DB}77.5\\
Revise-Detect & \cellcolor[HTML]{B0CADC}76.2 & \cellcolor[HTML]{FAFCFD}51.6 & \cellcolor[HTML]{CADBE8}67.6 & \cellcolor[HTML]{96B8D1}84.8 & \cellcolor[HTML]{F3F7FA}53.9 & \cellcolor[HTML]{D0DFEA}65.6 & \cellcolor[HTML]{A0BFD5}81.5\\
ZipPy & \cellcolor[HTML]{EFF4F8}55.4 & \cellcolor[HTML]{D0DFEA}65.6 & \cellcolor[HTML]{FEFCFB}48.8 & \cellcolor[HTML]{E5EDF4}58.6 & \cellcolor[HTML]{F2F6F9}54.4 & \cellcolor[HTML]{C7D9E7}68.4 & \cellcolor[HTML]{F0F5F9}54.9\\
PHD & \cellcolor[HTML]{EFC2AF}23.6 & \cellcolor[HTML]{F2CEBF}28.9 & \cellcolor[HTML]{F3D2C4}30.6 & \cellcolor[HTML]{F0C6B4}25.3 & \cellcolor[HTML]{EDBBA6}20.7 & \cellcolor[HTML]{F1CAB9}27.0 & \cellcolor[HTML]{F0C5B3}24.9\\
\bottomrule\end{tabular}
\par\smallskip
{\fontsize{7.2}{8.5}\selectfont\setlength{\fboxsep}{1.2pt}
AUROC (\%)\enspace \colorbox[HTML]{E18B67}{\makebox[15pt][c]{\strut $0$}}
\colorbox[HTML]{E7A285}{\makebox[15pt][c]{\strut $10$}}
\colorbox[HTML]{EDB9A4}{\makebox[15pt][c]{\strut $20$}}
\colorbox[HTML]{F3D1C2}{\makebox[15pt][c]{\strut $30$}}
\colorbox[HTML]{F9E8E1}{\makebox[15pt][c]{\strut $40$}}
\colorbox[HTML]{FFFFFF}{\makebox[15pt][c]{\strut $50$}}
\colorbox[HTML]{E1EBF2}{\makebox[15pt][c]{\strut $60$}}
\colorbox[HTML]{C3D6E5}{\makebox[15pt][c]{\strut $70$}}
\colorbox[HTML]{A4C2D7}{\makebox[15pt][c]{\strut $80$}}
\colorbox[HTML]{86ADCA}{\makebox[15pt][c]{\strut $90$}}
\colorbox[HTML]{6899BD}{\makebox[15pt][c]{\strut $100$}}\quad\colorbox[HTML]{BFBFBF}{\strut Column best}
\par}
\caption{AUROC (\%) on scorable AI generations, their rewrites, and 1,000 human paragraphs.}\label{tab:ranking}
\end{minipage}

%% file: tables/backbone_results.tex
\begin{table}[!htb]
\centering\fontsize{8.5}{11.5}\selectfont
\setlength{\tabcolsep}{0pt}
\begin{tabular*}{\columnwidth}{@{\extracolsep{\fill}}c cc cc@{}}\toprule
\multirow{2}{*}{\textbf{Score}} & \multicolumn{2}{c}{\textbf{Falcon-7B}} & \multicolumn{2}{c}{\textbf{Llama-3-8B}}\\
\cmidrule(lr){2-3}\cmidrule(lr){4-5}
& Gap & 95\% CI & Gap & 95\% CI\\\midrule
Log-Likelihood & $-3.5$ & $[-4.0, -2.9]$ & $-3.0$ & $[-3.6, -2.6]$\\
Rank & $-2.1$ & $[-2.9, -1.5]$ & $-1.9$ & $[-2.6, -1.1]$\\
Log-Rank & $-3.1$ & $[-3.6, -2.7]$ & $-3.3$ & $[-3.8, -2.7]$\\
DetectLLM-LRR & $-2.3$ & $[-2.9, -1.7]$ & $-3.0$ & $[-3.7, -2.5]$\\
\bottomrule\end{tabular*}
\caption{Continuation--Direct recall gap (pp) at 5\% FPR for two instruction-tuned scoring models.}\label{tab:backbones}
\end{table}

%% file: sections/12_appendix_d_writing_tasks.tex
\section{Academic Writing Tasks}\label{app:additional}

\subsection{Length-Matched Task Comparisons}
We compare Continuation and Direct Rewrite for the same source and generator. Table~\ref{tab:diagnostics} reports recall and the paired gap for all 7,997 pairs and for the 3,442 pairs in which the longer passage has at most 10\% more words than the shorter one.

\begin{table*}[p]
\input{tables/diagnostics}
\end{table*}

\paragraph{Near copies in Direct Rewrite.}
No AI generation or humanized passage exactly matches a human paragraph. Applying the near-copy criteria in Appendix~\ref{app:writing_tasks} to Direct Rewrite identifies 147 near copies, mostly from DeepSeek. Removing the corresponding source--generator pairs leaves the median recall gap unchanged at 8.7 pp. The same 20 detectors show lower recall on both source-grounded tasks than on either open-ended task.

\subsection{Human Continuations}
Removing the opening sentence leaves 999 nonempty human continuations. We pair each with the eight AI continuations of the same sentence.

\begin{figure*}[t]
\centering\includegraphics[width=\textwidth]{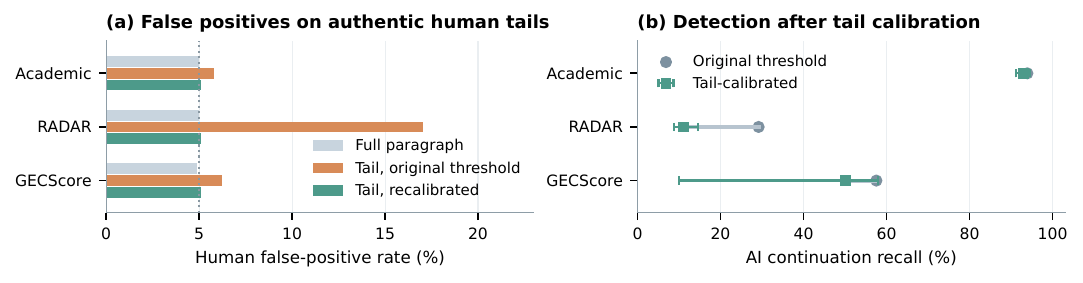}
\caption{False positives and continuation recall under full-paragraph and human-continuation calibration. Error bars show 95\% intervals.}\label{fig:tails}
\end{figure*}

Figure~\ref{fig:tails} compares the original full-paragraph threshold with thresholds calibrated on human continuations. To isolate the choice of reference, we also calibrate on full paragraphs using the same five paper folds (Table~\ref{tab:tails}). For both reference types, we calibrate on sources with both scores in four folds and evaluate the same AI continuations in the fifth. We resample papers 2,000 times, holding folds fixed and recalibrating in each draw.

The pairwise win rate measures how often an AI continuation scores higher than its human counterpart, counting ties as half a win.

\input{tables/tail_results}

\paragraph{Task ordering under matched calibration.}
We compare all four tasks on 7,965 complete source--generator pairs with human continuation scores for every detector. Under five-fold calibration, changing only the Continuation reference from full paragraphs to human continuations preserves the lower recall on both source-grounded tasks for 19 of the original 20 detectors.

%% file: tables/diagnostics.tex
\begin{minipage}{\textwidth}
\centering\fontsize{8}{8.7}\selectfont
\setlength{\tabcolsep}{0pt}\renewcommand{\arraystretch}{1.02}
\begin{tabular}{@{}C{87pt}C{37pt}C{34pt}C{33pt}C{78pt}C{37pt}C{34pt}C{33pt}C{78pt}@{}}\toprule
& \multicolumn{4}{c}{\textbf{All pairs} ($n=7{,}997$)} & \multicolumn{4}{c}{\textbf{Length-matched pairs} ($n=3{,}442$)}\\
\cmidrule(lr){2-5}\cmidrule(lr){6-9}
\textbf{Detector} & Direct & Cont. & Gap & 95\% CI & Direct & Cont. & Gap & 95\% CI\\\midrule
\addlinespace[3pt]\rowcolor{TableGroup}\multicolumn{9}{c}{\strut\color{TableTrained}\bfseries\scshape Training-based (15)}\\\addlinespace[2pt]
Desklib Academic & 36.7 & 93.9 & $+57.2$ & $[+53.3, +61.7]$ & 38.1 & 95.1 & $+57.0$ & $[+52.5, +62.1]$\\
Desklib General & 32.5 & 78.1 & $+45.6$ & $[+43.3, +47.7]$ & 34.2 & 81.1 & $+46.9$ & $[+44.0, +49.3]$\\
DeBERTa-ConPara & 32.3 & 60.1 & $+27.8$ & $[+25.8, +29.5]$ & 35.5 & 64.4 & $+28.9$ & $[+26.0, +31.5]$\\
MAGE Longformer & 15.8 & 36.0 & $+20.1$ & $[+18.0, +22.4]$ & 16.7 & 37.7 & $+20.9$ & $[+18.5, +23.8]$\\
RADAR & 4.6 & 29.2 & $+24.7$ & $[+22.6, +26.9]$ & 4.5 & 34.4 & $+29.9$ & $[+27.4, +32.8]$\\
HC3 RoBERTa & 2.4 & 7.0 & $+4.7$ & $[+3.9, +5.8]$ & 2.4 & 7.6 & $+5.1$ & $[+4.1, +6.8]$\\
OpenAI RoBERTa & 1.5 & 5.0 & $+3.5$ & $[+2.9, +4.1]$ & 1.2 & 4.9 & $+3.7$ & $[+2.9, +4.5]$\\
PAWN++ & 3.1 & 23.4 & $+20.3$ & $[+19.1, +21.7]$ & 2.7 & 28.8 & $+26.1$ & $[+24.2, +28.3]$\\
BiScope & 4.5 & 9.4 & $+4.9$ & $[+3.9, +6.2]$ & 4.7 & 10.1 & $+5.4$ & $[+4.0, +7.1]$\\
MPU & 6.2 & 18.8 & $+12.6$ & $[+10.8, +14.1]$ & 6.6 & 19.8 & $+13.2$ & $[+10.9, +15.0]$\\
T5Sentinel & 22.5 & 31.2 & $+8.7$ & $[+6.4, +10.3]$ & 25.9 & 36.1 & $+10.1$ & $[+7.4, +12.3]$\\
LLM-DetectAIve & 69.8 & 65.9 & $-4.0$ & $[-6.6, -0.8]$ & 70.8 & 65.6 & $-5.1$ & $[-8.7, -1.1]$\\
LLMDet & 2.8 & 0.6 & $-2.1$ & $[-2.7, -1.5]$ & 2.6 & 0.4 & $-2.1$ & $[-2.9, -1.5]$\\
RepreGuard & 17.4 & 67.6 & $+50.1$ & $[+45.5, +54.2]$ & 18.4 & 71.1 & $+52.7$ & $[+48.1, +56.1]$\\
MoSEs (LR) & 2.4 & 6.1 & $+3.8$ & $[+3.0, +4.5]$ & 2.0 & 5.6 & $+3.6$ & $[+2.6, +4.6]$\\
\addlinespace[3pt]\rowcolor{TableGroup}\multicolumn{9}{c}{\strut\color{TableFree}\bfseries\scshape Training-free scores (12)}\\\addlinespace[2pt]
Fast-DetectGPT & 3.8 & 21.2 & $+17.5$ & $[+15.8, +18.8]$ & 3.9 & 25.3 & $+21.4$ & $[+18.9, +23.3]$\\
Binoculars & 4.2 & 20.7 & $+16.5$ & $[+14.8, +18.1]$ & 4.1 & 25.2 & $+21.1$ & $[+18.3, +23.4]$\\
Log-Likelihood & 3.7 & 0.2 & $-3.5$ & $[-4.0, -2.9]$ & 3.5 & 0.1 & $-3.3$ & $[-4.1, -2.7]$\\
Log-Rank & 3.4 & 0.3 & $-3.1$ & $[-3.6, -2.7]$ & 3.3 & 0.2 & $-3.1$ & $[-3.8, -2.5]$\\
DetectLLM-LRR & 3.1 & 0.7 & $-2.3$ & $[-2.9, -1.7]$ & 3.3 & 0.6 & $-2.7$ & $[-3.5, -1.9]$\\
Entropy & 5.6 & 35.2 & $+29.6$ & $[+21.2, +38.1]$ & 5.2 & 33.8 & $+28.6$ & $[+19.7, +37.9]$\\
Rank & 3.6 & 1.5 & $-2.1$ & $[-2.9, -1.5]$ & 3.6 & 1.3 & $-2.3$ & $[-3.2, -1.5]$\\
Lastde++ & 2.7 & 20.6 & $+17.9$ & $[+16.0, +20.6]$ & 3.0 & 23.2 & $+20.2$ & $[+17.3, +23.7]$\\
GECScore & 17.6 & 57.6 & $+40.0$ & $[+33.5, +43.7]$ & 18.8 & 62.3 & $+43.5$ & $[+37.5, +47.6]$\\
Revise-Detect & 25.0 & 32.4 & $+7.4$ & $[+5.2, +10.7]$ & 28.6 & 35.2 & $+6.6$ & $[+3.7, +9.9]$\\
ZipPy & 2.7 & 7.3 & $+4.6$ & $[+2.0, +8.0]$ & 2.6 & 6.2 & $+3.6$ & $[+1.1, +7.0]$\\
PHD & 2.1 & 0.0 & $-2.1$ & $[-2.6, -1.5]$ & 1.8 & 0.0 & $-1.8$ & $[-2.3, -1.1]$\\
\bottomrule\end{tabular}
\caption{Recall (\%) and the Continuation--Direct Rewrite gap (pp) before and after length matching.}\label{tab:diagnostics}
\end{minipage}

%% file: tables/tail_results.tex
\begin{table*}[p]
\centering\fontsize{8}{8.7}\selectfont
\setlength{\tabcolsep}{0pt}\renewcommand{\arraystretch}{1.02}
\begin{tabular}{@{}C{87pt}C{51pt}C{54pt}C{47pt}C{53pt}C{57pt}C{51pt}C{51pt}@{}}\toprule
& \multicolumn{3}{c}{\textbf{Original threshold}} & \multicolumn{3}{c}{\textbf{Five-fold calibration}} & \\
\cmidrule(lr){2-4}\cmidrule(lr){5-7}
\textbf{Detector} & \shortstack{FPR\\Full text} & \shortstack{FPR\\Cont.} & \shortstack{Recall\\AI cont.} & \shortstack{Recall\\Full ref.} & \shortstack{Recall\\Cont. ref.} & \shortstack{FPR\\Cont. ref.} & \shortstack{Pairwise\\win rate}\\\midrule
\addlinespace[3pt]\rowcolor{TableGroup}\multicolumn{8}{c}{\strut\color{TableTrained}\bfseries\scshape Training-based (15)}\\\addlinespace[2pt]
Desklib Academic & 5.0 & 5.8 & 93.9 & 93.8 & 93.0 & 5.1 & 98.5 \\
Desklib General & 5.0 & 3.7 & 78.1 & 78.2 & 79.7 & 4.9 & 93.9 \\
DeBERTa-ConPara & 5.0 & 6.7 & 60.1 & 60.0 & 57.6 & 4.9 & 87.6 \\
MAGE Longformer & 5.0 & 5.1 & 36.0 & 35.7 & 35.9 & 5.1 & 71.3 \\
RADAR & 5.0 & 17.0 & 29.2 & 29.1 & 11.0 & 5.1 & 51.8 \\
HC3 RoBERTa & 5.0 & 5.7 & 7.0 & 7.2 & 6.4 & 4.9 & 38.4 \\
OpenAI RoBERTa & 5.0 & 6.5 & 5.0 & 4.9 & 4.4 & 5.1 & 30.7 \\
PAWN++ & 5.0 & 6.9 & 23.4 & 23.3 & 22.0 & 4.9 & 41.8 \\
BiScope & 4.8 & 6.7 & 9.4 & 9.5 & 8.2 & 5.1 & 39.7 \\
MPU & 5.0 & 6.8 & 18.8 & 18.7 & 15.8 & 5.2 & 62.7 \\
T5Sentinel & 5.0 & 12.1 & 31.2 & 30.4 & 18.0 & 5.2 & 63.8 \\
LLM-DetectAIve & 5.0 & 5.8 & 65.9 & 66.2 & 62.7 & 5.0 & 93.0 \\
LLMDet & 5.0 & 4.3 & 0.6 & 0.6 & 0.8 & 5.0 & 32.6 \\
RepreGuard & 5.0 & 5.2 & 67.6 & 67.4 & 67.3 & 4.9 & 98.4 \\
MoSEs (LR) & 5.0 & 7.7 & 6.1 & 6.1 & 4.5 & 4.8 & 25.2 \\
\addlinespace[3pt]\rowcolor{TableGroup}\multicolumn{8}{c}{\strut\color{TableFree}\bfseries\scshape Training-free scores (12)}\\\addlinespace[2pt]
Fast-DetectGPT & 5.0 & 4.1 & 21.2 & 21.1 & 22.7 & 5.0 & 54.0 \\
Binoculars & 5.0 & 6.0 & 20.6 & 20.3 & 19.7 & 4.8 & 53.4 \\
Log-Likelihood & 5.0 & 4.5 & 0.2 & 0.2 & 0.2 & 5.1 & 18.5 \\
Log-Rank & 5.0 & 5.1 & 0.3 & 0.3 & 0.3 & 5.3 & 18.5 \\
DetectLLM-LRR & 5.0 & 5.1 & 0.7 & 0.7 & 0.7 & 5.2 & 21.5 \\
Entropy & 5.0 & 9.8 & 35.1 & 35.5 & 18.2 & 5.1 & 81.7 \\
Rank & 5.0 & 4.8 & 1.5 & 1.5 & 1.5 & 5.4 & 40.7 \\
Lastde++ & 5.0 & 4.6 & 20.6 & 20.8 & 21.8 & 5.3 & 65.1 \\
GECScore & 4.9 & 6.2 & 57.5 & 56.9 & 50.2 & 5.1 & 90.1 \\
Revise-Detect & 5.0 & 4.5 & 32.4 & 32.9 & 33.9 & 5.0 & 77.7 \\
ZipPy & 5.0 & 3.8 & 7.3 & 7.5 & 11.9 & 5.0 & 73.1 \\
PHD & 5.0 & 6.4 & 0.0 & 0.0 & 0.0 & 4.7 & 4.4 \\
\bottomrule\end{tabular}
\caption{Continuation detection (\%). Five-fold recall uses either full human paragraphs or human continuations for calibration.}\label{tab:tails}
\end{table*}

%% file: sections/13_appendix_e_humanization.tex
\section{Humanization Attacks}\label{app:attacks}

\subsection{Editing Magnitude}
We lowercase both passages, tokenize them into runs of word characters and divide word-level Levenshtein distance by the longer passage's word count. We form quartiles separately for each humanizer on $\mathcal P$.

\begin{figure*}[t]
\centering\includegraphics[width=\textwidth]{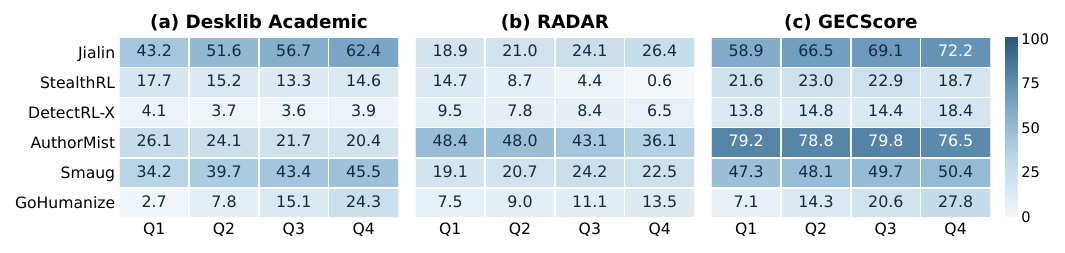}
\caption{Adjusted escape rates (\%) from the lowest (Q1) to highest (Q4) edit-distance quartile within each humanizer.}\label{fig:editing}
\end{figure*}

We divide each detector's original scores into deciles, merging tied boundaries. For each initial decision, we retain task--decile combinations with scored rewrites in all four quartiles and weight them by their pooled frequencies (Figure~\ref{fig:editing}). We repeat the analysis for rewrites within 10\% of the original word count.

\subsection{Joint Detection Across Humanizers}
After StealthRL rewriting, Desklib Academic misses 2,900 previously detected generations and flags 3,099 previously missed ones. Its decisions change on 20.2\% of pairs despite a net recall increase of 0.7 pp.

If a detector flags $m$ of six rewrites, it flags all rewrites from $k$ tools sampled uniformly without replacement with probability $\binom{m}{k}/\binom{6}{k}$, zero for $m<k$. Figure~\ref{fig:persistence}a averages this probability over initially flagged generations.

Table~\ref{tab:joint} compares the fraction of initially detected generations with at least one missed rewrite against the highest single-tool escape rate. We recalibrate each detector and identify the initially detected generations in each bootstrap draw.

\input{tables/joint_results}

\paragraph{Removing one humanizer at a time.}
Across all subsets of five tools on $\mathcal P$, the median gain over the best remaining tool ranges from 9.3 to 12.2 pp. Removing StealthRL raises the highest joint recall from 22.1\% to 22.7\%. Removing Jialin produces the largest increase, to 30.6\%.

\paragraph{Rewrites that retain numerals.}
Of the generations in $\mathcal P$, 15,695 contain standalone integers or decimals, including citation years. We check whether each digit string, with its optional decimal part, occurs equally often in both texts. Match rates range from 20.8\% for StealthRL to 91.0\% for DetectRL-X.

Among initially flagged generations in this subset, the median escape rate across 27 detectors falls from 97.8\% to 85.0\% when the missed rewrite must retain all numerals. Applying this criterion to both the six tools and each tool alone gives a median gain of 28.4 pp (95\% CI 27.3--31.1). We recalibrate each detector and reselect its best tool in 2,000 paper bootstrap draws.

\subsection{Semantic Fidelity of Humanized Texts}\label{app:fidelity}
\input{tables/fidelity}

\paragraph{Evaluation.}
We sample 16 generations without replacement from each of the 32 generator--task combinations in $\mathcal P$. For each of the 512 generations, Doubao-Seed-2.1-Turbo \citep{doubaoseed21} evaluates all six rewrites independently, without model names or detector scores. At temperature zero, it judges whether the rewrite preserves the central scientific claim, method or explanation. The rubric allows compression and omission of supporting details but rejects changes to key quantities, comparisons or essential conditions. The supplement provides the prompt and labels.

\paragraph{Fidelity across humanizers.}
The judge rates 2,843 of 3,072 rewrites (92.5\%) as faithful. Rates range from 78.1\% for StealthRL to 99.8\% for DetectRL-X (Table~\ref{tab:fidelity}a). Excluding generations by Doubao changes each estimate by less than 1 pp.

\paragraph{Escape under a fidelity constraint.}
For each detector, we count an escape only if the same rewrite passes the fidelity check and scores below threshold. All initially flagged generations remain in the denominator. We resample the 203 source papers 2,000 times, keeping thresholds and judgments fixed and reselecting the best tool in each draw.

For the eight detectors with at least 30\% initial recall on $\mathcal P$, the fidelity constraint reduces the median escape rate more for the best single tool than for the six tools together (Table~\ref{tab:fidelity}b). The median gain over the best single tool is 17.0 pp (95\% CI 13.7--19.0). On the 319 generations for which all six rewrites pass the check, the median gain remains 12.5 pp (95\% CI 9.9--15.6). Different humanizers thus evade detection on partly distinct passages even when all rewrites qualify.

\subsection{Length Controls for StealthRL}
\begin{figure*}[t]
\centering\includegraphics[width=\textwidth]{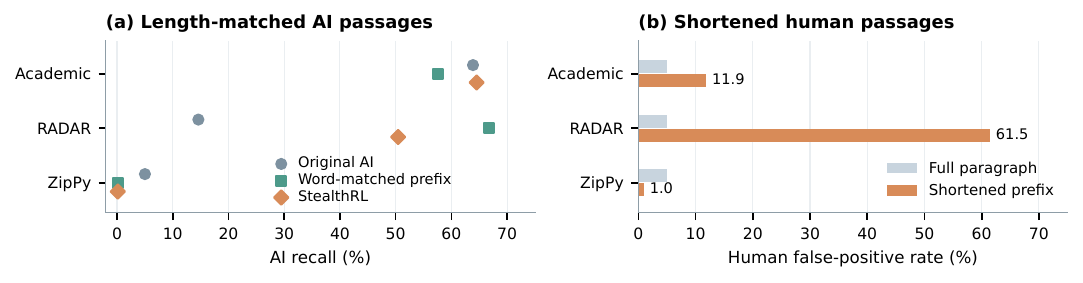}
\caption{Length controls for (a) StealthRL rewrites and (b) human paragraphs.}\label{fig:prefix}
\end{figure*}

StealthRL shortens 29,635 generations in $\mathcal P$ and raises RADAR's recall on all four tasks (Figure~\ref{fig:attacktasks}). We truncate each of these generations to the length of its rewrite. RADAR flags the unedited prefixes more often than the rewrites (Figure~\ref{fig:prefix}a).

We repeat the comparison on 14,880 pairs for which a prefix ending at a sentence boundary falls within 10\% of the rewrite's length. The direction of the recall difference remains the same for all three detectors.

\paragraph{Shortening human paragraphs.}
We shorten each human paragraph using the median rewrite-to-generation length ratio for its AI generations, rounding to the nearest word. At the original threshold, RADAR flags over half of these excerpts (Figure~\ref{fig:prefix}b). Sensitivity to short texts raises false positives as well as recall.

\subsection{Sensitivity to Output Filtering}
Using all valid rewrites from each tool changes recall shifts by at most 1.3 pp relative to $\mathcal P$.

Restoring verbatim copies changes GoHumanize recall by at most 1.5 pp. Including copies with valid rewrites from the other five tools changes joint recall by at most 0.2 pp overall and 0.5 pp among initially flagged generations.

%% file: tables/joint_results.tex
\begin{table*}[tp]
\centering\fontsize{8.5}{10.3}\selectfont
\setlength{\tabcolsep}{0pt}\renewcommand{\arraystretch}{1.02}
\begin{tabular}{@{}C{87pt}C{54pt}C{34pt}C{45pt}C{68pt}C{57pt}C{49pt}C{47pt}@{}}\toprule
& & \multicolumn{3}{c}{Joint recall (\%)} & \multicolumn{3}{c}{Escape among flagged (\%)} \\
\cmidrule(lr){3-5}\cmidrule(l){6-8}
\textbf{Detector} & Flagged ($n$) & All & Flagged & 95\% CI & Best single & Any of six & Gain (pp) \\\midrule
\addlinespace[3pt]\rowcolor{TableGroup}\multicolumn{8}{c}{\strut\color{TableTrained}\bfseries\scshape Training-based (15)}\\\addlinespace[2pt]
Desklib Academic & 18,935 & 20.8 & 32.5 & [30.0, 34.6] & 56.5 & 67.5 & 11.0 \\
Desklib General & 15,032 & 7.3 & 14.4 & [13.1, 16.1] & 71.6 & 85.6 & 14.0 \\
DeBERTa-ConPara & 14,013 & 6.9 & 14.5 & [12.2, 16.9] & 62.7 & 85.5 & 22.8 \\
MAGE Longformer & 6,872 & 1.0 & 4.4 & [3.4, 5.4] & 72.7 & 95.6 & 22.9 \\
RADAR & 4,328 & 6.8 & 45.8 & [43.6, 47.7] & 42.1 & 54.2 & 12.1 \\
HC3 RoBERTa & 1,184 & 0.0 & 0.4 & [0.1, 1.0] & 94.7 & 99.6 & 4.9 \\
OpenAI RoBERTa & 771 & 0.0 & 1.0 & [0.2, 2.0] & 89.9 & 99.0 & 9.1 \\
PAWN++ & 3,566 & 0.1 & 0.8 & [0.4, 1.3] & 91.1 & 99.2 & 8.0 \\
BiScope & 2,077 & 0.1 & 1.5 & [0.7, 2.7] & 88.1 & 98.5 & 10.4 \\
MPU & 3,405 & 0.1 & 0.4 & [0.2, 0.7] & 96.3 & 99.6 & 3.3 \\
T5Sentinel & 9,660 & 0.4 & 1.0 & [0.4, 1.5] & 86.5 & 99.0 & 12.5 \\
LLM-DetectAIve & 21,850 & 5.0 & 6.4 & [5.2, 7.8] & 82.4 & 93.6 & 11.1 \\
LLMDet & 484 & 0.0 & 0.8 & [0.0, 2.0] & 93.8 & 99.2 & 5.4 \\
RepreGuard & 12,517 & 22.1 & 52.3 & [45.3, 57.3] & 35.6 & 47.7 & 12.1 \\
MoSEs (LR) & 1,278 & 0.0 & 0.3 & [0.0, 0.6] & 99.4 & 99.7 & 0.3 \\
\addlinespace[3pt]\rowcolor{TableGroup}\multicolumn{8}{c}{\strut\color{TableFree}\bfseries\scshape Training-free scores (12)}\\\addlinespace[2pt]
Fast-DetectGPT & 3,491 & 0.0 & 0.1 & [0.0, 0.2] & 99.2 & 99.9 & 0.7 \\
Binoculars & 3,526 & 0.0 & 0.1 & [0.0, 0.4] & 99.0 & 99.9 & 0.9 \\
Log-Likelihood & 381 & 0.2 & 13.4 & [7.4, 19.4] & 60.9 & 86.6 & 25.7 \\
Log-Rank & 373 & 0.2 & 14.5 & [7.0, 20.9] & 61.4 & 85.5 & 24.1 \\
DetectLLM-LRR & 444 & 0.2 & 11.5 & [4.8, 16.8] & 70.9 & 88.5 & 17.6 \\
Entropy & 4,930 & 5.0 & 29.1 & [22.1, 35.2] & 50.9 & 70.9 & 20.1 \\
Rank & 604 & 0.1 & 3.6 & [1.3, 6.6] & 76.8 & 96.4 & 19.5 \\
Lastde++ & 3,129 & 0.0 & 0.1 & [0.0, 0.1] & 99.4 & 99.9 & 0.5 \\
GECScore & 11,640 & 1.3 & 3.1 & [1.2, 4.5] & 78.4 & 96.9 & 18.4 \\
Revise-Detect & 10,392 & 0.3 & 0.8 & [0.5, 1.5] & 89.9 & 99.2 & 9.2 \\
ZipPy & 1,486 & 0.1 & 1.1 & [0.2, 2.8] & 97.4 & 98.9 & 1.5 \\
PHD & 286 & 0.1 & 10.8 & [3.0, 19.4] & 66.8 & 89.2 & 22.4 \\
\bottomrule\end{tabular}
\caption{Joint recall and escape across six humanizers. Gain is the increase over the best single tool (pp).}\label{tab:joint}
\end{table*}

%% file: tables/fidelity.tex
\begin{table*}[tp]
\centering\fontsize{8.5}{11.5}\selectfont
\setlength{\tabcolsep}{0pt}
\begin{tabular}{@{}C{98pt}C{45pt}C{58pt}C{61pt}C{62pt}C{46pt}C{81pt}@{}}\toprule
\rowcolor{TableGroup}\multicolumn{7}{c}{\strut\color{TableTrained}\textbf{(a) Rewrites judged faithful (\%)}}\\
\textbf{Humanizer} & Direct & Notes & Continuation & Topic & Overall & 95\% CI\\\midrule
Jialin & 96.9 & 99.2 & 99.2 & 100.0 & 98.8 & [97.8, 99.6] \\
StealthRL & 69.5 & 71.1 & 81.3 & 90.6 & 78.1 & [74.4, 81.8] \\
DetectRL-X & 99.2 & 100.0 & 100.0 & 100.0 & 99.8 & [99.4, 100.0] \\
AuthorMist & 83.6 & 83.6 & 93.0 & 92.2 & 88.1 & [85.3, 90.8] \\
Smaug & 89.1 & 88.3 & 96.1 & 98.4 & 93.0 & [90.6, 95.1] \\
GoHumanize & 97.7 & 96.9 & 98.4 & 96.9 & 97.5 & [95.9, 98.8] \\
\end{tabular}\par\nointerlineskip
\begin{tabular}{@{}C{88pt}C{39pt}C{41pt}C{41pt}C{46pt}C{41pt}C{41pt}C{46pt}C{68pt}@{}}\midrule
\rowcolor{TableGroup}\multicolumn{9}{c}{\strut\color{TableTrained}\textbf{(b) Escape among initially flagged generations (\%)}}\\
 & & \multicolumn{3}{c}{All rewrites} & \multicolumn{4}{c}{Rewrites judged faithful}\\
\cmidrule(lr){3-5}\cmidrule(lr){6-9}
\textbf{Detector} & Flagged & Best & Any & Gain (pp) & Best & Any & Gain (pp) & 95\% CI for gain\\\midrule
LLM-DetectAIve & 374 & 82.1 & 94.1 & 12.0 & 73.5 & 93.3 & 19.8 & [15.7, 22.2] \\
Desklib Academic & 339 & 57.8 & 69.0 & 11.2 & 56.6 & 68.1 & 11.5 & [8.3, 14.8] \\
Desklib General & 254 & 72.8 & 86.6 & 13.8 & 71.7 & 85.8 & 14.2 & [10.1, 18.4] \\
DeBERTa-ConPara & 231 & 60.6 & 86.1 & 25.5 & 60.2 & 84.8 & 24.7 & [18.7, 30.2] \\
RepreGuard & 222 & 34.2 & 42.8 & 8.6 & 34.2 & 42.3 & 8.1 & [4.9, 11.7] \\
GECScore & 200 & 79.0 & 98.0 & 19.0 & 71.5 & 96.5 & 25.0 & [18.9, 30.3] \\
Revise-Detect & 184 & 92.4 & 99.5 & 7.1 & 90.2 & 99.5 & 9.2 & [5.3, 13.5] \\
T5Sentinel & 170 & 86.5 & 98.8 & 12.4 & 77.1 & 98.8 & 21.8 & [14.7, 25.7] \\
\bottomrule
\end{tabular}
\caption{Fidelity and escape on 512 AI generations. Best and Any denote escape with the best single tool and at least one of six tools, respectively.}\label{tab:fidelity}
\end{table*}

%% file: sections/14_appendix_f_calibration.tex
\section{Calibration and Benchmark Design}\label{sec:sens}

\subsection{Calibration Across Papers}
We divide source papers into five folds. For each fold, we calibrate on human paragraphs from the other four folds and evaluate the held-out human paragraphs, their AI generations and the corresponding rewrites. Across 27 detectors and seven conditions (original generations and six humanizers), recall differs from full-sample calibration by at most 1.3 pp. Across detectors, the held-out FPR ranges from 4.7\% to 5.5\%.

\input{tables/external}

\subsection{Threshold Transfer Across Corpora}
We calibrate seven classifiers at a 5\% FPR budget on each of three external corpora. We hold out approximately 20\% of source groups in RAID and 20\% of questions in English HC3, and use the official MAGE test split. For each corpus, we measure recall in domain and apply the same threshold to the human paragraphs in SciDet-Bench.

The resulting FPR depends on both the detector and the calibration corpus (Table~\ref{tab:external}). For example, thresholds calibrated on HC3 yield 96.6\% FPR for HC3 RoBERTa and 3.4\% for Desklib Academic.

\subsection{False Positives by Manuscript Section}
Table~\ref{tab:sections} reports false positives for the 916 paragraphs in the four most frequent manuscript sections. We use the same threshold across sections for each detector.

RADAR flags 4.5\% of introduction passages and 5.8\% of methods passages. For each of the 29 papers with both sections, we subtract the introduction FPR from the methods FPR. The mean difference is $+2.0$ pp (95\% interval $[-3.4,7.5]$ pp, 2,000 bootstrap draws of these papers at the fixed threshold).

\input{tables/section_results}

%% file: tables/external.tex
\begin{table*}[t]
\centering\fontsize{8.5}{12.2}\selectfont
\setlength{\tabcolsep}{0pt}\renewcommand{\arraystretch}{1.02}
\begin{tabular}{@{}C{91pt}C{50pt}C{50pt}C{50pt}C{50pt}C{50pt}C{50pt}C{50pt}@{}}\toprule
& \multicolumn{4}{c}{Recall with target-corpus calibration (\%)} & \multicolumn{3}{c}{FPR on arXiv using source threshold (\%)}\\
\cmidrule(lr){2-5}\cmidrule(l){6-8}
\textbf{Detector} & RAID & HC3 & MAGE & Sci.\ gen. & RAID & HC3 & MAGE\\\midrule
Desklib Academic & 86.5 & 99.3 & 53.4 & 64.0 & 2.4 & 3.4 & 0.8\\
Desklib General & 95.2 & 99.5 & 69.9 & 50.1 & 20.7 & 10.8 & 1.9\\
DeBERTa-ConPara & 99.8 & 100.0 & 96.2 & 45.6 & 21.2 & 21.0 & 2.0\\
MAGE Longformer & 67.0 & 96.3 & 92.8 & 22.7 & 0.5 & 12.5 & 19.7\\
RADAR & 63.5 & 0.7 & 5.6 & 14.0 & 2.8 & 0.0 & 0.0\\
HC3 RoBERTa & 32.6 & 99.9 & 17.3 & 3.8 & 0.0 & 96.6 & 0.0\\
OpenAI RoBERTa & 57.2 & 93.6 & 31.6 & 2.5 & 2.4 & 3.9 & 1.0\\
\bottomrule\end{tabular}
\caption{Recall with in-domain calibration and arXiv false-positive rates after threshold transfer at a nominal 5\% FPR.}\label{tab:external}
\end{table*}

%% file: tables/section_results.tex
\begin{table*}[t]
\centering\fontsize{8.5}{12.2}\selectfont
\setlength{\tabcolsep}{0pt}\renewcommand{\arraystretch}{1.02}
\begin{tabular}{@{}C{97pt}C{86pt}C{86pt}C{86pt}C{86pt}@{}}\toprule
\textbf{Detector} & Introduction & Methods & Results & Body \\\midrule
\addlinespace[3pt]\rowcolor{TableGroup}\multicolumn{5}{c}{\strut\color{TableTrained}\bfseries\scshape Training-based (15)}\\\addlinespace[2pt]
Desklib Academic & 9/132 (6.8) & 10/226 (4.4) & 9/218 (4.1) & 14/340 (4.1) \\
Desklib General & 2/132 (1.5) & 14/226 (6.2) & 15/218 (6.9) & 14/340 (4.1) \\
DeBERTa-ConPara & 6/132 (4.5) & 9/226 (4.0) & 12/218 (5.5) & 20/340 (5.9) \\
MAGE Longformer & 6/132 (4.5) & 11/226 (4.9) & 11/218 (5.0) & 18/340 (5.3) \\
RADAR & 6/132 (4.5) & 13/226 (5.8) & 12/218 (5.5) & 17/340 (5.0) \\
HC3 RoBERTa & 4/132 (3.0) & 7/226 (3.1) & 19/218 (8.7) & 16/340 (4.7) \\
OpenAI RoBERTa & 2/132 (1.5) & 9/226 (4.0) & 18/218 (8.3) & 18/340 (5.3) \\
PAWN++ & 6/132 (4.5) & 16/226 (7.1) & 8/218 (3.7) & 19/340 (5.6) \\
BiScope & 4/132 (3.0) & 9/226 (4.0) & 11/218 (5.0) & 22/340 (6.5) \\
MPU & 4/132 (3.0) & 6/226 (2.7) & 21/218 (9.6) & 16/340 (4.7) \\
T5Sentinel & 7/132 (5.3) & 11/226 (4.9) & 15/218 (6.9) & 14/340 (4.1) \\
LLM-DetectAIve & 15/132 (11.4) & 7/226 (3.1) & 12/218 (5.5) & 10/340 (2.9) \\
LLMDet & 11/132 (8.3) & 9/226 (4.0) & 15/218 (6.9) & 13/340 (3.8) \\
RepreGuard & 20/132 (15.2) & 6/226 (2.7) & 7/218 (3.2) & 12/340 (3.5) \\
MoSEs (LR) & 1/132 (0.8) & 15/226 (6.6) & 10/218 (4.6) & 20/340 (5.9) \\
\addlinespace[3pt]\rowcolor{TableGroup}\multicolumn{5}{c}{\strut\color{TableFree}\bfseries\scshape Training-free scores (12)}\\\addlinespace[2pt]
Fast-DetectGPT & 3/132 (2.3) & 13/226 (5.8) & 12/218 (5.5) & 18/340 (5.3) \\
Binoculars & 5/132 (3.8) & 13/226 (5.8) & 10/218 (4.6) & 18/340 (5.3) \\
Log-Likelihood & 3/132 (2.3) & 21/226 (9.3) & 5/218 (2.3) & 20/340 (5.9) \\
Log-Rank & 4/132 (3.0) & 22/226 (9.7) & 5/218 (2.3) & 18/340 (5.3) \\
DetectLLM-LRR & 6/132 (4.5) & 15/226 (6.6) & 8/218 (3.7) & 17/340 (5.0) \\
Entropy & 8/132 (6.1) & 10/226 (4.4) & 9/218 (4.1) & 16/340 (4.7) \\
Rank & 10/132 (7.6) & 14/226 (6.2) & 7/218 (3.2) & 17/340 (5.0) \\
Lastde++ & 12/132 (9.1) & 13/226 (5.8) & 9/218 (4.1) & 13/340 (3.8) \\
GECScore & 14/132 (10.6) & 6/226 (2.7) & 14/218 (6.4) & 11/340 (3.2) \\
Revise-Detect & 5/132 (3.8) & 10/226 (4.4) & 14/218 (6.4) & 18/340 (5.3) \\
ZipPy & 4/132 (3.0) & 12/226 (5.3) & 11/218 (5.0) & 18/340 (5.3) \\
PHD & 3/132 (2.3) & 10/226 (4.4) & 11/218 (5.0) & 23/340 (6.8) \\
\bottomrule\end{tabular}
\caption{Human false positives by manuscript section at the global threshold, reported as flagged/total (\%).}\label{tab:sections}
\end{table*}

%% file: sections/15_appendix_g_linguistic_analysis.tex
\section{Linguistic Analysis}\label{app:linguistic}

\subsection{Linguistic Feature Extraction}
We measure lexical overlap as the proportion of 4-grams in an AI generation that also occur in its human source. We lowercase both texts, treat each sequence of word characters as a token and count repeated 4-grams in the generation each time they occur.

For each feature in Figures~\ref{fig:linguistic_tasks} and~\ref{fig:linguistic_humanizers}, we use pairs with observations for both passages. We standardize the mean paired difference by the standard deviation of the combined observations from both conditions.

\paragraph{Parsing and mathematical notation.}
We parse all 222,425 passages in full using Stanza 1.15.1 \citep{stanza}. We use the default English models for tokenization, multiword token expansion, POS tagging, lemmatization, dependency parsing and constituency parsing. The dependency parser uses the combined English character language model and the constituency parser uses the PTB3-revised model.

For parsing, we replace TeX expressions with \texttt{FORMULA} and citation and cross-reference commands with \texttt{REFERENCE}. We control for the number of mathematical spans and the fraction of characters they occupy. We exclude placeholders from entity grids. Detectors score the original passages.
\paragraph{Sentence structure.}
We measure dependency depth and distance, constituency depth, noun-phrase length, phrase nesting, passives, coordination, nonfinite verbs and nominal modification. We also measure diversity in POS sequences, dependency patterns and constituency templates.

Dependency distance is the absolute difference between the positions of a dependent and its head, excluding root edges. We normalize this distance by sentence length minus one. For a constituency tree of length $L$, we divide its depth by $\max(1,\log_2(L+1))$. We measure noun-phrase and prepositional-phrase nesting by the maximum number of NP/NML or PP nodes, respectively, on a root-to-leaf path and average over sentences.

We count one clause per sentence plus one for each occurrence of the dependency relations \texttt{ccomp}, \texttt{xcomp}, \texttt{advcl}, \texttt{acl} and \texttt{acl:relcl}. We identify passive sentences by a passive voice feature or a passive auxiliary or subject relation.

\subsection{Structural Inheritance}
We represent each passage by three distributions that omit word identities. The first captures adjacent POS trigrams after removing punctuation. The second records the POS tags of each dependent and its head together with their dependency relation. The third captures constituency templates up to two edges below the root. Let $z_k(x)$ denote the distribution for representation $k$ and $d_{\mathrm{JS}}$ the square root of Jensen--Shannon divergence with base-two logarithms. For a generation $x$ with human source $h$, we define structural inheritance as
\begin{equation}\label{eq:inheritance}
\begin{aligned}
I_k(x,h)={}&\frac{1}{|\mathcal C_h|}\sum_{h'\in\mathcal C_h}d_{\mathrm{JS}}(z_k(x),z_k(h'))\\
&-d_{\mathrm{JS}}(z_k(x),z_k(h)).
\end{aligned}
\end{equation}
The comparison set $\mathcal C_h$ contains up to five paragraphs from other papers in the same discipline and section category. We select those closest to $h$ in log word count. A positive $I_k$ means that $x$ is structurally closer to its own source than to these paragraphs on average.

Matched paragraphs are available for 31,357 AI generations and 185,628 rewrites. This covers 3,367 of the 3,442 length-matched Direct Rewrite and Continuation pairs. For each of the eight generators, Direct Rewrite shows greater POS and dependency inheritance than Continuation. For both differences, the pointwise confidence intervals obtained by resampling papers exclude zero.

\subsection{Discourse Features}
\paragraph{Paragraph continuity.}
Following the entity-grid approach \citep{entitygrid}, we identify entities by recurring noun and proper-noun lemmas without resolving coreference. For each entity in each sentence, we record the first applicable role in the order subject (S), object (O), other (X) and absent. We measure the frequencies of all 16 transitions between adjacent sentences, the Jaccard similarity of their noun sets, whether a subject lemma recurs in the next sentence and the number of distinct entities per sentence. We also identify sentence-initial connectives expressing addition, contrast, cause, sequence, example, condition or conclusion.

\paragraph{Rhetorical functions.}
We use Qwen3.5-9B \citep{qwen35} to assign each numbered sentence one of six roles in paragraph context (Background, Objective, Method, Result, Interpretation or Other). Method includes experimental settings, definitions, assumptions and analytical steps. We use greedy decoding with thinking disabled and provide no information about the generator, task or detector. We obtain complete sentence-level annotations for 99.8\% of passages.

We measure role proportions, entropy, role changes between sentences, transition frequencies and the distance between the passage's role-transition distribution and that of its human source. We give each sentence equal weight within a paragraph and each paragraph equal weight in the corpus mean.

\subsection{Sensitivity to Rhetorical Annotation}
To assess how the choice of annotator affects the estimated share of Method sentences, we compare Qwen with two SciBERT classifiers \citep{scibert} trained on CSAbstruct \citep{csabstruct} and PubMed RCT \citep{pubmedrct}.\footnote{We use \href{https://huggingface.co/gubartz/cls_scibert_abstruct}{\texttt{gubartz/cls\_scibert\_abstruct}} and \href{https://huggingface.co/gubartz/cls_scibert_pubmed_rct}{\texttt{gubartz/cls\_scibert\_pubmed\_rct}}.} Both SciBERT classifiers evaluate each Stanza-segmented sentence independently with a 512-token input limit.

For Qwen, we measure the fraction of sentences labeled Method in context. For SciBERT, we average the Method probabilities assigned to individual sentences. Table~\ref{tab:role_sensitivity} shows that Qwen and the PubMed RCT classifier assign a higher Method share to Direct Rewrite than to Continuation. The CSAbstruct classifier shows a small difference in the opposite direction.

\begin{table}[t]
\centering\fontsize{8.5}{12.2}\selectfont
\setlength{\tabcolsep}{0pt}
\begin{tabular}{@{}C{\dimexpr\columnwidth-120pt\relax}C{40pt}C{40pt}C{40pt}@{}}\toprule
\textbf{Annotator} & \textbf{Direct} & \textbf{Cont.} & $\boldsymbol{\Delta}$ \\\midrule
Qwen3.5-9B (context) & 52.8 & 31.5 & $+21.3$ \\
SciBERT (CSAbstruct) & 43.9 & 45.2 & $-1.3$ \\
SciBERT (PubMed RCT) & 21.9 & 6.9 & $+15.0$ \\\bottomrule
\end{tabular}
\caption{Mean Method share (\%) and Direct--Continuation gap (pp).}\label{tab:role_sensitivity}
\end{table}

\subsection{Predicting Detector Decisions}
\input{tables/linguistic_full}
\paragraph{Targets and controls.}
Each detector scores the passage alone. We model its decisions using the paired sources. The targets are detection of an AI generation, $f_d(x^{\mathrm A};t_d)$, and escape of a rewrite, $1-f_d(x^{\mathrm R};t_d)$, conditional on initial detection. We include every scored generation and every scored rewrite of a flagged generation, even outside $\mathcal P$.

We measure overlap and structural distances to the original human paragraph (Table~\ref{tab:feature_groups}). Matched paragraphs enter only Equation~\ref{eq:inheritance}.

\begin{table*}[tp]
\centering\fontsize{8.5}{11.5}\selectfont
\setlength{\tabcolsep}{0pt}
\begin{tabular}{@{}C{57pt}@{\hspace{8pt}}>{\raggedright\arraybackslash}p{220pt}@{\hspace{12pt}}>{\raggedright\arraybackslash}p{\dimexpr\textwidth-297pt\relax}@{}}
\toprule
\textbf{Group} & \textbf{Features of the scored passage} & \textbf{Source or experiment information}\\\midrule
Controls & Log word count, sentence count, number of mathematical spans and fraction of characters in mathematics. & Generator, task, discipline and manuscript section. For escape, we also use the humanizer and original detector score.\\\addlinespace[5pt]
Surface & Moving-average type--token ratio, word length, sentence-length statistics and rates of stopwords, repeated 4-grams, numbers, acronyms, mathematics, citations and punctuation. & 4-gram overlap with the human source.\\\addlinespace[5pt]
Syntax & Sentence structure, including clause count, phrase nesting, dependency distance and passive voice. & Distances to the human source based on POS trigrams, dependency patterns and constituency templates.\\\addlinespace[5pt]
Discourse & Entity continuity, sentence-initial connectives, rhetorical roles and role transitions. & Distance between the role-transition distributions of the passage and its human source.\\
\bottomrule
\end{tabular}
\caption{Predictors of detection and escape grouped by the information needed to compute them.}\label{tab:feature_groups}
\end{table*}

\paragraph{Feature comparisons.}
In Table~\ref{tab:linguistic_full}, we add syntax and discourse to the controls and surface features (\emph{Base}), separately and together (\emph{Full}). \emph{No roles} removes all rhetorical features from Full, retaining entity continuity and connectives.

\paragraph{Held-out prediction.}
We fit ridge regressions (penalty 10) on five paper-disjoint folds shared across detectors and feature sets. We use the training folds to estimate medians for imputation, identify features with missing values and standardize predictors. For $N_d$ outcomes $y_d(x)$ and held-out predictions $\widehat p_d(x)$ clipped to $[0,1]$, the Brier score is
\begin{equation}\label{eq:diagnostic_brier}
B_d=\frac{1}{N_d}\sum_x\bigl(\widehat p_d(x)-y_d(x)\bigr)^2.
\end{equation}

\paragraph{Uncertainty.}
We resample papers 2,000 times for pointwise 95\% intervals on paired differences, keeping thresholds and held-out predictions fixed. For simultaneous intervals, we use 10,000 shared paper resamples across 108 error reductions (27 detectors, two outcomes, two feature groups). In each draw we take the maximum absolute deviation from the observed reductions, each scaled by its bootstrap standard error. We use the 95th percentile of these maxima to construct all 108 simultaneous intervals.

%% file: tables/linguistic_full.tex
\begin{table*}[tp]
\centering\fontsize{8}{10.7}\selectfont
\setlength{\tabcolsep}{0pt}\renewcommand{\arraystretch}{1.02}
\begin{tabular}{@{}C{86pt}C{34pt}C{37pt}C{38pt}C{33pt}C{35pt}C{34pt}C{37pt}C{38pt}C{33pt}C{35pt}@{}}\toprule
& \multicolumn{5}{c}{\textbf{AI generations}} & \multicolumn{5}{c}{\textbf{Attack escape given parent detection}} \\
\cmidrule(lr){2-6}\cmidrule(l){7-11}
\textbf{Detector} & Base & $+\mathrm{Syn}$ & $+\mathrm{Disc}$ & Full & No roles & Base & $+\mathrm{Syn}$ & $+\mathrm{Disc}$ & Full & No roles \\\midrule
\addlinespace[3pt]\rowcolor{TableGroup}\multicolumn{11}{c}{\strut\color{TableTrained}\bfseries\scshape Training-based (15)}\\\addlinespace[2pt]
Desklib Academic & 114.2 & $+3.0^{\dagger}$ & $+2.2^{\dagger}$ & 109.5 & 110.5 & 121.0 & $+2.0^{\dagger}$ & $+1.4^{\dagger}$ & 117.7 & 118.2 \\
Desklib General & 154.1 & $+5.9^{\dagger}$ & $+6.1^{\dagger}$ & 143.2 & 146.9 & 160.0 & $+2.9^{\dagger}$ & $+2.8^{\dagger}$ & 154.2 & 155.6 \\
DeBERTa-ConPara & 144.1 & $+2.6^{\dagger}$ & $+3.7^{\dagger}$ & 138.4 & 139.2 & 172.0 & $+1.9^{\dagger}$ & $+1.9^{\dagger}$ & 168.2 & 168.8 \\
MAGE Longformer & 139.2 & $+3.6^{\dagger}$ & $+2.6^{\dagger}$ & 134.0 & 134.5 & 177.7 & $+3.6^{\dagger}$ & $+1.3^{\dagger}$ & 172.2 & 172.4 \\
RADAR & 69.1 & $+3.0^{\dagger}$ & $+1.5^{\dagger}$ & 65.2 & 65.6 & 107.2 & $+0.6^{\dagger}$ & $+0.4$ & 106.2 & 106.4 \\
HC3 RoBERTa & 30.9 & $+0.5^{\dagger}$ & $+0.2^{\dagger}$ & 30.3 & 30.3 & 177.2 & $+1.9$ & $+0.8$ & 173.7 & 173.0 \\
OpenAI RoBERTa & 22.6 & $+0.0$ & $+0.0$ & 22.5 & 22.5 & 181.5 & $-0.7$ & $-0.9$ & 183.4 & 182.5 \\
PAWN++ & 67.8 & $+1.9^{\dagger}$ & $+1.7^{\dagger}$ & 64.5 & 64.7 & 165.5 & $+1.5^{\dagger}$ & $+1.2$ & 162.6 & 162.3 \\
BiScope & 50.3 & $+0.7^{\dagger}$ & $+0.8^{\dagger}$ & 48.8 & 48.9 & 192.6 & $+0.7$ & $+0.2$ & 191.7 & 191.1 \\
MPU & 71.2 & $+2.0^{\dagger}$ & $+1.2^{\dagger}$ & 68.2 & 68.2 & 154.0 & $+2.2^{\dagger}$ & $+1.0^{\dagger}$ & 150.1 & 149.6 \\
T5Sentinel & 146.7 & $+2.8^{\dagger}$ & $+2.1^{\dagger}$ & 142.0 & 142.0 & 166.8 & $+2.8^{\dagger}$ & $+2.2^{\dagger}$ & 161.7 & 162.4 \\
LLM-DetectAIve & 151.1 & $+2.1^{\dagger}$ & $+1.2^{\dagger}$ & 148.1 & 148.2 & 141.5 & $+2.0^{\dagger}$ & $+1.9^{\dagger}$ & 138.1 & 138.7 \\
LLMDet & 15.3 & $+0.2$ & $-0.0$ & 15.2 & 15.2 & 158.7 & $+1.2$ & $-6.3$ & 162.7 & 160.3 \\
RepreGuard & 115.2 & $+4.8^{\dagger}$ & $+4.7^{\dagger}$ & 107.1 & 109.3 & 104.4 & $+0.8^{\dagger}$ & $+1.1^{\dagger}$ & 102.4 & 103.3 \\
MoSEs (LR) & 30.0 & $+0.4^{\dagger}$ & $+0.4^{\dagger}$ & 29.3 & 29.3 & 130.6 & $+2.2^{\dagger}$ & $-0.5$ & 128.5 & 128.4 \\
\addlinespace[3pt]\rowcolor{TableGroup}\multicolumn{11}{c}{\strut\color{TableFree}\bfseries\scshape Training-free scores (12)}\\\addlinespace[2pt]
Fast-DetectGPT & 65.4 & $+1.7^{\dagger}$ & $+1.1^{\dagger}$ & 62.9 & 63.1 & 127.9 & $+1.1^{\dagger}$ & $+0.0$ & 126.5 & 126.3 \\
Binoculars & 64.6 & $+1.8^{\dagger}$ & $+1.1^{\dagger}$ & 62.1 & 62.3 & 126.7 & $+1.3^{\dagger}$ & $+0.5$ & 124.7 & 124.6 \\
Log-Likelihood & 11.8 & $+0.0$ & $-0.0$ & 11.8 & 11.8 & 132.4 & $+7.1$ & $-5.6$ & 129.0 & 125.9 \\
Log-Rank & 11.7 & $+0.0$ & $-0.0$ & 11.7 & 11.7 & 132.6 & $+6.0$ & $-6.8$ & 134.2 & 128.0 \\
DetectLLM-LRR & 13.5 & $+0.0$ & $-0.0$ & 13.5 & 13.5 & 166.3 & $+0.0$ & $-3.4$ & 171.0 & 168.3 \\
Entropy & 117.0 & $+1.5^{\dagger}$ & $+1.9^{\dagger}$ & 113.7 & 113.9 & 156.0 & $+1.1^{\dagger}$ & $+2.0^{\dagger}$ & 152.9 & 153.1 \\
Rank & 18.8 & $+0.0$ & $-0.1$ & 18.8 & 18.8 & 186.9 & $-0.3$ & $-1.8$ & 190.4 & 185.6 \\
Lastde++ & 71.0 & $+1.5^{\dagger}$ & $+1.1^{\dagger}$ & 68.7 & 69.0 & 140.6 & $+0.7$ & $+0.3$ & 139.5 & 139.5 \\
GECScore & 153.3 & $+1.5^{\dagger}$ & $+0.0$ & 152.1 & 151.8 & 173.6 & $+1.4^{\dagger}$ & $+0.3$ & 172.1 & 172.1 \\
Revise-Detect & 191.3 & $+1.2^{\dagger}$ & $+1.4^{\dagger}$ & 189.4 & 189.8 & 154.2 & $+1.4^{\dagger}$ & $+1.2^{\dagger}$ & 152.1 & 152.6 \\
ZipPy & 36.2 & $+0.5^{\dagger}$ & $+1.4^{\dagger}$ & 34.1 & 34.1 & 107.8 & $+0.8$ & $+4.0^{\dagger}$ & 102.2 & 102.7 \\
PHD & 8.3 & $+0.0$ & $-0.0$ & 8.3 & 8.3 & 197.1 & $-0.6$ & $-17.4$ & 217.1 & 204.3 \\
\bottomrule\end{tabular}
\caption{Held-out Brier scores ($\times 10^3$, lower is better). $+\mathrm{Syn}$ and $+\mathrm{Disc}$ report reductions from Base. $\dagger$ marks reductions with simultaneous 95\% intervals above zero.}\label{tab:linguistic_full}
\end{table*}